\documentclass[twoside,11pt, preprint]{article}

\usepackage{jmlr2e}

\usepackage[hypcap=true]{caption}
\usepackage{hyperref}
\usepackage{xcolor}

\definecolor{mydarkblue}{rgb}{0,0.08,0.45}
  \hypersetup{ %
    pdftitle={},
    pdfsubject={},
    pdfkeywords={ReLU networks, rescaling symmetry, conservation laws, invariant sets, geometric invariant theory, gradient flow, deep learning},
    pdfborder=0 0 0,
    pdfpagemode=UseNone,
    colorlinks=true,
    linkcolor=mydarkblue,
    citecolor=mydarkblue,
    filecolor=mydarkblue,
    urlcolor=mydarkblue,
    }

\usepackage{amsmath}
\usepackage{wrapfig}
\usepackage{lipsum}
\usepackage{subcaption}
\usepackage{cutwin}
\usepackage{multirow}  
\usepackage{bbm}  
\usepackage{cleveref}
\usepackage{algorithm}
\usepackage{algpseudocode}
\usepackage{parskip}

\usepackage{mathtools}
\usepackage{physics}

\newcommand{\Hset}{\mathcal{H}}
\newcommand{\Hcirc}{\mathring{\mathcal{H}}}
\newcommand{\Tcirc}{\mathring{\Theta}}
\newcommand{\R}{\mathbb{R}}
\newcommand{\Fc}{F_{c}^{\theta}}
\newcommand{\tV}{\tilde{V}}
\newcommand{\groupG}{\mathcal{T}}
\newcommand{\orb}{T}

\newif\ifshowcomments

\usepackage{lastpage}
\jmlrheading{23}{2026}{1-\pageref{LastPage}}{1/21; Revised 5/22}{9/22}{21-0000}{Pierrick Leroy, Marco Nurisso and Francesco Vaccarino}

\ShortHeadings{Rescaling geometry and dynamics in ReLU networks}{Leroy, Nurisso \& Vaccarino}
\firstpageno{1}

\begin{document}
\title{Rescaling shapes the geometry and dynamics of learning in ReLU networks}

\author{\name Pierrick Leroy \email pierrick.leroy@polito.it \\
       \addr Dipartimento di Scienze Matematiche\\
       Politecnico di Torino\\
       Torino, Italy
       \AND
       \name Marco Nurisso \email marco.nurisso@princeton.edu \\
       \addr Data and Intelligent Systems\\
       Princeton University\\
       Princeton, New Jersey, US
       \AND
       \name Francesco Vaccarino \email francesco.vaccarino@polito.it \\
       \addr Dipartimento di Scienze Matematiche\\
        Politecnico di Torino\\
       Torino, Italy}

\editor{My editor}

\maketitle

\begin{abstract}
The rescaling symmetry of neural networks with homogeneous activations partitions the parameter space into orbits of observationally equivalent configurations.
Gradient flow then confines every trajectory to an \emph{invariant set} $\Hset(c)$, a quadratic algebraic affine set fixed at initialization and indexed by the \emph{balance vector} $c$.
Prior work has revealed how gradient flow dynamics can be influenced by the geometry and topology of the invariant set where training starts.
In this paper, we characterize, for a general class of networks (DAGs), the relationships and trade-offs between different invariant sets, and thus different initializations, from three complementary points of view: functional, topological, and dynamical.
Among all invariant sets, the \emph{balanced} $\Hset(0)$ is singled out as the most identifiable one and as the categorical quotient of the parameter space by the rescaling action.
\end{abstract} 


\section{Introduction}\label{sec:intro}
Neural networks can be seen as maps from a parameter space to a space of functions, and these maps are generally not injective: multiple parameters can implement the same function.
This phenomenon, called \emph{non-identifiability} \citep{sussmann1992uniqueness,chen1993geometry}, results from the \emph{symmetries} of the parametrization: transformations that change the parameters without changing the function.
In ReLU networks, two families of symmetries exist for every architecture and parameter configuration: the \emph{permutations} of hidden neurons and the positive \emph{rescalings} of their weights.
These symmetries shape both the geometry of the parameter space and the way networks are trained \citep{zhao2025}.

The rescaling symmetry, in particular, comes from the fact that multiplying the input weights of a hidden neuron by $\alpha>0$ and its output weights by $\alpha^{-1}$ does not change the implemented function.
As in Noether's theorem in physics, this continuous symmetry comes with a conserved quantity \citep{kunin2020}.
Under gradient flow, the \emph{balance} of each hidden neuron, i.e., the difference between the squared norms of its input and output weights, does not change during the training process \citep{du2018anips}.
The vector $c$ of the balances is therefore fixed at initialization, and the whole trajectory remains in an \emph{invariant set} $\Hset(c)$ specified by these conservation laws, a quadratic algebraic affine set of the parameter space \citep{nurisso2024a,nurisso2025}.
This means that training does not explore the parameter space, but one slice of it, chosen before training starts.

One of these slices is particularly significant.
The \emph{balanced} set $\Hset(0)$, where every neuron has input and output weights of equal norm, has been shown to be the subspace of parameters where the training dynamics implies an intrinsic gradient flow in a lifted rescaling-invariant space \cite{marcotte2026intrinsic}.
Moreover, it is the target of weight-balancing algorithms \citep{stock2019equi,saul2023}, the space in which some methods optimize \citep{alexos2025pacai}, the standard assumption of multiple theoretical analyses \citep{arora2019,boursier2022gradient}, and the set toward which weight decay drives training \citep{kunin2020,lindsey2025}.
Previous work has studied individual invariant sets: their topology, which can obstruct training \citep{nurisso2024a}, and their geometry and singularities \citep{nurisso2025}.
Much less is known about how different invariant sets relate to each other.

In this paper, we study this relation for networks defined on general directed acyclic graphs (DAGs), from three complementary points of view.
From the functional point of view, all invariant sets are equally expressive.
A parameter configuration can be moved from $\Hset(c)$ to $\Hset(c')$ by a unique rescaling, for every $c$, if and only if it is \emph{circulating}, meaning that every hidden neuron lies on a path with nonzero weight from input to output.
Hence, all invariant sets contain the same functions when restricted to circulating parameters.
Topologically, the circulating parts of all invariant sets are homeomorphic, and the invariant sets differ only in how these homeomorphic pieces are glued together at the non-circulating configurations, which we identify with subnetworks.
Dynamically, all invariant sets carry the same loss landscape, but with different geometries.
The balance bounds how fast gradient flow can reorient each neuron's larger side and constrains the dynamics around subnetwork configurations (containing dead neurons); its sign, in particular, decides whether a dead neuron can be revived or will remain dead.
Moreover, the effect of rescalings can be emulated by a particular class of per-edge learning rates, deepening the dynamical link.
Among all invariant sets, $\Hset(0)$ is special.
The balanced invariant set is the only one free of non-identifiability at subnetworks: every dead neuron is represented by a single point, and $\Hset(0)$ is the quotient of the parameter space by the rescaling symmetry in the sense of geometric invariant theory (GIT).

\subsection{Contributions}\label{sec:contributions}
Our contributions are as follows.
\begin{itemize}
  \item We prove that a parameter admits a unique rescaling to $\Hset(c)$ for every $c$ if and only if it is circulating (\Cref{thm:unique_rescaling}). The circulating locus is therefore fibered by the invariant sets, each realizing the same functions. We give a block-coordinate algorithm that computes the rescaling from one invariant set to any other, with a convergence proof, and includes existing weight-balancing schemes as special cases (\Cref{alg:rescaling}, \Cref{prop:algo_convergence}).
  \item We show that the circulating parts of any two invariant sets are homeomorphic (\Cref{prop:homeomorphism}), and that the invariant sets differ only at the non-circulating locus.
  A non-circulating parameter forces the existence of at least one dead neuron, whose local optimization space is a sphere of radius $\sqrt{|c_v|}$ that collapses to a singular point for $\Hset(0)$ (\Cref{lem:dead_locus_neuron}).
  This makes $\Hset(0)$ more identifiable (\Cref{prop:subnetwork_h0}).
  \item We prove that $\Hset(0)$ is the set of minimal vectors of the rescaling action and is homeomorphic to its GIT quotient (\Cref{lem:git_minimal}, \Cref{thm:git_homeo}). This makes precise the sense in which the balanced cone is the quotient of the parameter space by the rescaling symmetry.
  \item We show that all invariant sets carry the same loss landscape with different metrics, and prove a speed limit: gradient flow on $\Hset(c)$ needs a time proportional to $|c_v|$ to reorient the larger side of a neuron $v$, for any architecture (\Cref{thm:speed_limit}).
  \item We study trajectories near the dead locus; a dead neuron can be revived on $\Hset(c)$ with $c_v>0$, at a rate set by its balance, while on $\Hset(0)$ it is permanent (\Cref{prop:gradient_dead_locus,prop:revival_rate}).
  We illustrate both results in teacher--student networks and in the revival of pruned neurons on MNIST.
  \item We reinterpret rescalings as a class of per-block learning rates (\Cref{prop:rescaling_learning_rates}) and show that the set of training trajectories obtained with per-edge learning rates is strictly larger in general.
\end{itemize}

\subsection{Related work}\label{sec:related}

\paragraph{Symmetries and the geometry of the parametrization.}
For most architectures, permutations and rescalings are the only symmetries of a ReLU network on an open set of parameters \citep{phuong2019,bona-pellissier2023,grillo2026identifiable}. However, specific parameters and architectures can admit additional ones \citep{grigsby2023p4icml,gegenfurtner2026symmetries}.
Permutation symmetries organize the loss landscape into families of equivalent critical points \citep{brea2019,simsek2021}, and, under weight decay or gradient noise, symmetries constrain the solutions found by training \citep{ziyin2024symmetry}; we refer to \citet{zhao2025} for a recent survey.
Neuroalgebraic geometry studies the parametrization map itself, whose image is the neuromanifold and whose fibers contain the orbits of the symmetries \citep{kileel2019expressive,marchetti2025invitation}.
In this picture, sparse subnetworks are special: for polynomial networks, they give rise to singularities of the neuromanifold \citep{shahverdi2026razor}.
We work on the parameter side of the same map and find that subnetworks play a similar role: the way the circulating parameters are glued together at subnetworks is the origin of the topological difference between invariant sets, and these subnetworks are the singular points of $\Hset(0)$.

\paragraph{Handling the rescaling symmetry.}
Since \citet{dinh2017} observed that rescalings change the flatness of a minimum without changing the function, a line of work has designed quantities that are invariant under rescalings, such as flatness measures \citep{yi2019,tsuzuku2019,petzka2019,rangamani2019,kwon2021p3icml} and optimizers \citep{neyshabur2015anips,meng2019}, much as comparing minima modulo permutations revealed linear mode connectivity between independently trained networks \citep{entezari2022,ainsworth2023}.
A second line chooses a representative on every orbit and works with it.
Neurons are normalized to unit input norm \citep{huang2017,pittorino2022jsm}, or rescaled to minimize a norm over their orbit, which for the $\ell^2$ norm balances input and output weights \citep{stock2019equi,saul2023,alexos2025pacai}, or rescaled so that a kernel built from the path-lifting of the network matches a reference \citep{lebeurrier2026path}.
Teleportation moves the parameters along their orbit during training \citep{armenta2021b,zhao2023}, or more generally along a level set of the loss \citep{mishkin2023}.
These methods report gains in accuracy or convergence speed, but leave open what changes when the representative is changed.
Our results answer this question for the invariant sets, which are exactly the choices of representatives that gradient flow preserves.

\paragraph{Conservation laws.}
The balance is conserved under gradient flow \citep{du2018anips}, as an instance of a Noether-type correspondence between symmetries and conserved quantities \citep{kunin2020,tanaka2021noether,zhao2023a}.
\citet{marcotte2023abide} show that, for shallow ReLU networks, the balances are the only conservation laws. 
The same framework has been extended to momentum, under which they are lost \citep{marcotte2024keep}, to residual and attention architectures \citep{marcotte2025transformative}, and to multi-layer networks \citep{nguyen2026symmetries}.
Weight decay breaks the conservation: under $\ell^2$ regularisation the balance decays to zero \citep{kunin2020}, and in deep linear networks the regularizer is minimized exactly on the balanced set \citep{lindsey2025}.
Finite step sizes break it as well \citep{kunin2020}, and stochastic gradients drive the parameters toward a noise-balanced solution \citep{ziyin2023noise}.
In theoretical analyses of simple networks, a balanced initialization is a standard assumption that reduces the number of variables, both for deep linear networks \citep{arora2019} and for shallow ReLU networks \citep{boursier2022gradient}.
Closest to our dynamical results, \citet{kunin2024} show that, in a minimal two-layer model, the balance at initialization, weighted by the learning rates and together with the overall scale, controls the relative learning speed of the layers and the transition between lazy and rich learning.
Our speed limit gives a non-asymptotic version of this effect for arbitrary DAGs.

\paragraph{Geometric invariant theory.}
GIT replaces the often badly behaved orbit space of a group action by a quotient built from the closed orbits \citep{mumford1994geometric}, and the Kempf--Ness theorem describes it via norm-minimizing representatives \citep{kempf1979}, also over the reals \citep{richardson1990,bohm2017}.

\citet{lindsey2025} apply this to balancedness in \emph{deep linear} networks, where the balanced manifold $W_kW_k^\top=W_{k+1}^\top W_{k+1}$ plays the role of our cone: when the end-to-end matrix has full rank, the minimizers of the $\ell^2$ norm on each of its fibers, which are orbits of $\mathrm{GL}(d)^{N-1}$, are exactly the balanced points of the fiber \citep[Thm.~1]{lindsey2025}, the linear counterpart of \Cref{lem:git_minimal}.
Two differences set our setting apart.
The rescaling group is abelian with a trivial maximal compact subgroup, so a closed orbit meets $\Hset(0)$, and a circulating orbit meets every $\Hset(c)$, in exactly one point (\Cref{thm:git_kempfness,thm:unique_rescaling}), whereas in the linear case a fiber meets the balanced manifold in a whole orbit of $U(d)^{N-1}$.
Moreover, \citet{lindsey2025} assume that the end-to-end matrix has full rank, which excludes the linear analog of dead neurons. At the same time, our analysis covers the non-circulating locus, where the singularities of \Cref{subsec:top_structure} live.

Using quiver representations \citep{armenta2021}, \citet{armenta2021c} show that the quotient of the parameter space by rescalings and sign flips is described by the balanced parameters, where every hidden neuron has equal incoming and outgoing squared norm.
For ReLU networks, whose symmetries are rescalings alone, they take the balanced parameters as the definition of the quotient, which we prove.
\section{Setup and Preliminaries}
\label{sec:preliminaries}

\subsection{ReLU networks on directed acyclic graphs}

We model a neural network as a function
computed by a directed acyclic graph (DAG) $G = (V, E)$ with nodes $V$ and edges $E$.
The set of nodes, called neurons, $V$ is partitioned into input neurons $V_I$, where input data is fed, output neurons $V_O$, where the network output is read, and \emph{hidden} neurons $\tV = V \setminus (V_I \cup V_O)$, where the computation takes place.
Each edge $e = (u,v) \in E$ carries a scalar parameter $\theta_e \in \R$, so, upon ordering the edges, the full parameter vector can be written as a vector $\theta  \in \R^{|E|}=\Theta$ in the \emph{parameter space} $\Theta$.
Given $\theta\in\Theta$, we denote with $G_\theta$ the graph $G$ weighted by $\theta$, so that every edge $e$ with $\theta_e =0$ is removed from $G_\theta$.

For a hidden neuron $v \in \tV$, we write $\theta_v^+ \in \R^{|\mathcal{N}^+(v)|}$ for the vector of its in-weights and $\theta_v^- \in \R^{|\mathcal{N}^-(v)|}$ for its
out-weights, where $\mathcal{N}^+(v)$ (resp.\ $\mathcal{N}^-(v)$) denotes the set of
in-neighbors (resp.\ out-neighbors) of $v$.
If $x\in \R^{|\mathcal{N}^+(v)|} $ is the input to hidden neuron $v$, its computation can be written as $\theta_v^- \sigma((\theta_v^+)^\top x)$, where $\sigma$ is a nonlinear activation function $\sigma:\R\to \R$ applied component-wise. 
We denote the resulting neural network function with $f(\cdot;\theta): \R^{|V_I|} \to \R^{|V_O|}$.

For multi-layer perceptrons (MLPs), $G$ is a fully connected multi-layer DAG. The parameter configuration $\theta$ can be thought of as the vectorization of a tuple of matrices $W=(W^{(1)}, \dots, W^{(l)})$, where $l\in \mathbb N$ is the total number of layers, and, for each layer $i\in \{1,\dots, l\}$, the weight matrix $W^{(i)}$ is in $\mathbb R^{d_{i+1} \times \hat d_i}$, where $d_i$ is the width of layer $i$, and $\hat d_i$ is either $d_i$ or $d_i+1$, if we include biases.

\paragraph{Assumptions.}
We assume that in $G$, all hidden neurons contribute to the network computation; that is, the only neurons with zero in-degree or zero out-degree are the inputs $V_I$ and outputs $V_O$, respectively.
Any subgraph $G' \subseteq G$ that satisfies the same property is called a \emph{subnetwork}.

We further assume that the activation function $\sigma$ is \emph{positively homogeneous of degree 1},
meaning that $\sigma(\alpha z) = \alpha \sigma(z)$ for all $\alpha > 0$ and $z \in \R$.
ReLU $\max(z,0)$, Leaky ReLU $\max(z,0)+a \min(z,0)$ for $a > 0$ and linear maps satisfy this condition.  

\subsection{Rescaling symmetry}\label{sec:rescaling}

The homogeneity of $\sigma$ gives rise to a continuous group of symmetries acting on the neural network parameter space that preserves the encoded neural network function.
Fixing a hidden neuron $v \in \tV$ and a scalar $\alpha_v > 0$, rescaling the in-weights of $v$ by $\alpha_v$ and the out-weights by $\alpha_v^{-1}$ leaves the implemented function unchanged.  
More precisely, for any input $x$ to neuron $v$, 
\begin{equation}\label{eq:rescaling_def}
    (\alpha^{-1}\theta^-_v)\sigma((\alpha \theta^+_v)^\top x) = \theta^-_v\sigma((\theta^+_v)^\top x)\,\ \ \forall \alpha >0.
\end{equation}

We can write the rescaling symmetry for the whole network in vector form, as the action of the multiplicative group of vectors with positive elements $\groupG=(\R^{|\tilde{V}|}_+, \cdot)$ on $\Theta$ in the following way:
\begin{equation}
  \label{eq:rescaling_action}
  T_\alpha \theta = \exp(\tilde{B}^\top \log \alpha)\, \odot \theta,
\end{equation}
where the exponential and logarithm are applied element-wise, $\odot$ is the component-wise Hadamard product, and $\tilde{B} \in \{-1, 0, +1\}^{|\tV| \times |E|}$ is the node-edge \emph{incidence matrix} of $G$ with the rows associated with input and output nodes removed. 
Its entries are $\tilde{B}_{ve} = +1$ if $v$ is the head of edge $e$, $\tilde{B}_{ve} = -1$ if $v$ is its tail, and $\tilde{B}_{ve} = 0$ otherwise.
For example, for a single neuron $v$ with three inputs and two outputs, we have that $\tilde{B}=(1,1,1,-1,-1)$, $\alpha_v\in\R_+$ and 
\[
\exp(\tilde{B}^\top\log\alpha_v)= 
\begin{pmatrix}
    e^{\log \alpha_v}\\
    e^{\log \alpha_v}\\
    e^{\log \alpha_v}\\
    e^{-\log \alpha_v}\\
    e^{-\log \alpha_v}
\end{pmatrix} = \begin{pmatrix}
    \alpha_v\\
    \alpha_v\\
    \alpha_v\\
    \alpha_v^{-1}\\
    \alpha_v^{-1}
\end{pmatrix},
\]
which acts on $\theta = (\theta_{(1,v)},\theta_{(2,v)},\theta_{(3,v)},\theta_{(v,4)},\theta_{(v,5)})^\top$ as in \Cref{eq:rescaling_def}.

In layer-wise notation for an $l$-layer MLP, \Cref{eq:rescaling_action} reads
\begin{equation}
  \label{eq:rescaling_layerwise}
  T_\alpha W = \bigl(
     \mathrm{diag}(\alpha^{(1)})W^{(1)},\;
    \mathrm{diag}(\alpha^{(2)}) W^{(2)} \mathrm{diag}(\alpha^{(1)})^{-1},\;
    \ldots,\;
    W^{(l)} \mathrm{diag}(\alpha^{(l-1)})^{-1}
  \bigr).
\end{equation}
In the rest of the work, we will mainly use DAG notation, as it is more compact and easier to work with.

\begin{definition}[\cite{dinh2017}]
Two parameters $\theta, \theta' \in \Theta$ are said to be
\emph{observationally equivalent}, written $\theta \sim \theta'$, if the functions they implement are the same $f(\cdot;\theta)=f(\cdot;\theta')$.
\end{definition}
It follows that rescaling results in a family of observationally equivalent parameters. 
If there exists $\alpha \in \groupG$ such that $\theta' = T_\alpha \theta$ then it follows that $\theta\sim\theta'$. 
We denote with $\orb{\theta}$ the orbit of $\theta$ under rescaling  $\orb{\theta} = \{T_\alpha \theta \mid \alpha \in \groupG\}$.

\begin{figure}
    \centering
    \includegraphics[width=0.6\linewidth]{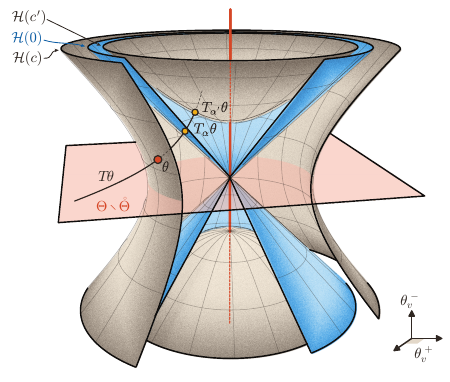}
    \caption{The parameter space of a single neuron with two inputs $\theta_v^+\in \R^2$ and one output $\theta_v^-\in \R$. The balanced invariant set $\mathcal{H}(0)$ is depicted in blue, while in grey, we show two other invariant sets. In red, the locus of non-circulating parameters, which, in this case, is the union of a plane and a line.}
    \label{fig:fibers}
\end{figure}

\subsection{Conservation laws and invariant sets}
\label{sec:conservation}

Let $L: \Theta \to \R$ be a loss function that depends on $\theta$ only through the output of the implemented function $f(\cdot;\theta)$, such as unregularized mean squared error.  
Since $L(T_\alpha \theta) = L(\theta)$ for all $\alpha \in \groupG$, the gradient $\nabla_\theta L(\theta)$ is orthogonal to the tangent space of the orbit at $\theta$ \citep[see][]{nurisso2025}:
\begin{equation}
  \label{eq:orthogonality}
  \nabla_\theta L(\theta) \;\perp\;  \orb{\theta}.
\end{equation}
If $\tilde{B}_v$ denotes the row of $\tilde{B}$ associated with the hidden neuron $v \in \tV$, the tangent direction corresponding to an infinitesimal rescaling at $v$ is $\tilde{B}_v \odot \theta$.
Equation~\eqref{eq:orthogonality} then implies
$ \nabla_\theta L(\theta)^\top (\tilde{B}_v \odot \theta ) = 0$, which under gradient flow
$\dot\theta = -\nabla_\theta L(\theta)$ gives
\begin{equation}
  \label{eq:conservation}
  \frac{\dd}{\dd t} \left(\sum_{i:i\to v}\theta_{(i,v)}^2(t)-\sum_{j:v\to j}\theta_{(v,j)}^2(t)\right) = \frac{\dd}{\dd t}(\tilde{B}\theta^2(t))_v=  0, \qquad \forall v \in \tV.
\end{equation}
The \emph{balance} of a parameter configuration $\theta$ at hidden neuron $v$ is
$c_v : = (\tilde{B}\theta^{2})_v$, and the \emph{balance vector}
$c = (c_v)_{v \in \tV} = \tilde{B}\theta^{2} \in \R^{|\tV|}$
is a conserved quantity under gradient flow.
This rewrites the well-known balance conservation laws of ReLU networks, proven in \cite{du2018anips, kunin2020}, and first presented in this form in \cite{nurisso2025}.

This means that every training trajectory is constrained to obey the conservation laws of \Cref{eq:conservation} or, from the geometric point of view, to lie on one of the following subsets of $\Theta$.
\begin{definition}[Invariant set, {\cite{nurisso2024a, nurisso2025}}]
  \label{def:invariant_set}
  Let $c \in \R^{|\tV|}$.  The \emph{invariant set} $\Hset(c)$ is the algebraic affine set
  
  \[
    \Hset(c) \;:=\; \bigl\{ \theta \in \Theta \bigm| \tilde{B}\theta^{2} = c \bigr\}.
  \]
  Every gradient flow trajectory initialized at a parameter with a balance vector $c$ is
  confined to $\Hset(c)$ for all time.
  The set $\Hset(0)$ is called the \emph{balanced} invariant set, or the \emph{balanced cone}, since
  it is closed under scalar multiplication: $\theta \in \Hset(0)$ implies
  $\lambda\theta \in \Hset(0)$ for all $\lambda \in \R$.
\end{definition}
\Cref{fig:fibers} illustrates the family of invariant sets for a single neuron.

\section{Functional and topological structure of the invariant sets}\label{sec:structure}

In this section, we study some aspects related to the structure of $\mathcal{H}(c)$.
We start in \Cref{sec:equivalence} from a functional point of view, asking whether the different invariant sets all contain the same functions, i.e., whether they are equivalent as hypothesis spaces of the neural network.
In \Cref{subsec:top_structure}, we focus on their topology and show that they are homeomorphic if we exclude their embedded subnetworks.
Finally, \Cref{subsec:git_quotient} identifies the balanced invariant set $\Hset(0)$ as the one that most faithfully represents the functional geometry of the neural network.

\subsection{Invariant sets are equally expressive}\label{sec:equivalence}
We start by studying when and how it is possible to map a parameter configuration to an equivalent representation on a different invariant set, extending previous results from \citet{saul2023,alexos2025pacai} that focus on the unique minimal-norm representative.
Our central goal is to prove that all invariant sets are equivalent from a functional point of view, and thus no initialization restricts the class of functions represented.

While the architecture of a neural network is typically fixed through training (except in special cases such as differentiable pruning), a hidden neuron that does not receive any input or does not carry its computation to the output does not contribute to the implemented function and can therefore be virtually removed from the computational graph $G_\theta$.
To formalize this, we introduce the concept of a ``circulating'' parameter configuration.
Analogous to the flow of a liquid through a network of pipes, a parameter configuration is circulating if no hidden neuron acts as a terminal source or sink within the parameter-weighted network topology. Thus, it contributes to the neural network's computation in principle.

\begin{figure}
    \centering
    \includegraphics[width=\linewidth]{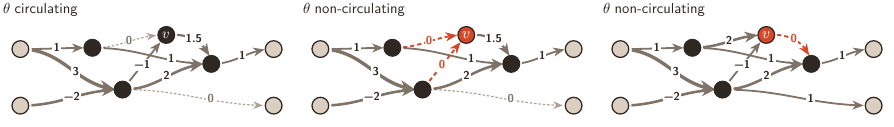}
    \caption{Examples of a DAG neural network $G$ and different parameter configurations on top of it. Highlighted in red are the edges $e\in E$ with zero weight $\theta_e=0$, interpreted as removed from $ G_\theta$. In the left panel, an example of a circulating parameter. In the middle and right panels, two examples of non-circulating parameters, with the hidden neuron $v$ not connected to the inputs (middle) or outputs (right).}
    \label{fig:circulating}
\end{figure}

\begin{definition}[Circulating parameter]\label{def:circulating-parameter}
    A parameter configuration $\theta\in \Theta$ is \emph{circulating} if every hidden neuron lies on a directed path with nonzero weights connecting the inputs $V_I$ to the outputs $V_O$; that is, it is connected to both inputs and outputs in $G_\theta$.
    We denote the set of circulating parameters by $\Tcirc$ and the corresponding \emph{circulating invariant set} by $\Hcirc(c) := \Hset(c) \cap \Tcirc$.
\end{definition}
The following result characterizes circulating parameters in terms of the neurons' local properties.
\begin{proposition}\label{prop:eq_cond_no_useless_neuron}
A parameter $\theta\in \Theta$ is circulating if and only if every hidden node has at least one nonzero incoming weight and one nonzero outgoing weight in $G_\theta$. That is $\theta_v^+\neq0$ and $\theta_v^-\neq0$ for every $v \in \tilde{V}$.
\end{proposition}
\begin{proof}  
$(\implies)$
    Suppose $\theta$ is circulating.
    Then there exists a nonzero-weight path from $v\in\tilde{V}$ to the output set $V_O$ and one from $V_I$ to $v$.
    Then, the first edges of these two paths correspond to nonzero output and input weights of $v$, respectively.
    $(\impliedby)$
    Let $v\in \tilde V$.
    By assumption, there exists at least one nonzero outgoing edge $(v,w_1)$.
    If $w_1\in V_O$, then there is a nonzero path to the output.
    If $w_1\notin V_O$, then $w_1$ is a hidden neuron, and by assumption there is another nonzero edge $(w_1, w_2)$.
    We can thus inductively choose a sequence of nonzero edges $(w_1, w_2, \dots)$.
    Since the computational graph has finite depth, this sequence will construct a nonzero path to the output upon termination.
    The proof for the input path follows by starting with $\theta_v^+\neq0$ and constructing the nonzero path backward.
\end{proof}

The first structural result of this paper shows that, when looking at circulating parameters, the different invariant sets $\Hcirc(c)$ are equivalent in terms of the functions they can represent.

\begin{theorem}[Existence and uniqueness of a rescaling]\label{thm:unique_rescaling}
    $\theta\in\Theta$ is circulating if and only if, for every $c \in \R^{|\tilde{V}|}$, there exists a unique rescaling of $\theta$ to $\Hcirc(c)$.
    That is
    \[
    \theta\in\Tcirc \iff \forall c \in \R^{|\tilde{V}|}\,  \  \exists!\, \alpha^*=\alpha^*(c,\theta) \in \R^{|\tilde{V}|}_+ \text{ such that } T_{\alpha^*}\theta \in \Hcirc(c) .
    \]
\end{theorem}
The proof is presented in the next section and works by constructing a potential function over the rescaling values $\alpha$ whose unique minimum coincides with  $\alpha^*$.
As we show, the existence and uniqueness of this minimum are related to the topology of the network's underlying computational graph.

\subsubsection{Proof of Theorem~\ref{thm:unique_rescaling}}\label{subsec:proof_of_thm1}
Define the following potential function, parametrized by $c\in \mathbb R^{|\tilde V|}$ and $\theta\in\Theta$
\begin{equation}\label{eq:potential_in_alpha}
    \begin{aligned}
        \Fc: \groupG & \to \mathbb R\\
        \alpha & \mapsto \frac{1}{2}\|T_\alpha\theta\|^2- c^\top \log\alpha.
    \end{aligned}
\end{equation}

$\Fc$ can be written as a difference of two sums, over the edges and over the hidden nodes:
\[
    \Fc(\alpha)=\frac{1}{2} \sum_{(u,v)\in E} \theta_{(u,v)}^2\alpha_v^2\alpha_u^{-2} - \sum_{w\in \tilde V}c_w\log\alpha_w\,.
\]
Here, the coordinates of $\alpha$ correspond to the neurons, and, with abuse of notation, we fix $\alpha_u=1$ for $u\in V_I\cup V_O$, since input and output neurons cannot be rescaled.

Since $\alpha_v>0$ for every $v$, we perform the change of variables
\[
    \beta = \log \alpha 
\]
where the logarithm is applied component-wise.

For simplicity, we will write $\Fc(\beta)$ in place of $(\Fc\circ \exp)(\beta)=\Fc(\alpha)$.
In the variable $\beta$, $\Fc$ becomes:
\begin{equation}\label{eq:potential_in_beta}
    \Fc(\beta) = \frac{1}{2} \sum_{(u,v)\in E} \theta_{(u,v)}^2e^{2(\beta_v-\beta_u)} -  c^\top \beta.
\end{equation}

The composition of an affine function followed by a convex function is convex; thus, the summands $\beta\mapsto \theta_{(u,v)}^2 e^{2(\beta_v-\beta_u)}$ are all convex, and so is their sum. 
The dot product is linear in $\beta$; hence it has a zero Hessian and does not contribute to the convexity of $\Fc$. 
Therefore, $\Fc$ is convex in $\beta$ and smooth.

We now introduce preliminary lemmas necessary to prove the main result.
The first lemma shows that critical points of the potential of \Cref{eq:potential_in_beta} correspond to rescalings that send $\theta$ to $\Hset(c)$.
\begin{lemma}\label{lem:crit_points}
    Let $c$ be in $\mathbb R^{|\tilde V|}$. Then
    \[
        \nabla_\beta \Fc(\beta)=0 \iff T_\alpha\theta\in \mathcal H(c)
    \]
where $\alpha=\exp(\beta)$.
\end{lemma}
\begin{proof}
    We compute the partial derivative w.r.t. $\beta_k$ for a hidden neuron with index $k$
    \begin{equation}
        \begin{aligned}
            \frac{\partial \Fc}{\partial\beta_k}(\beta)
            &=\sum_{(u,v)\in E}\theta_{(u,v)}^2(\delta_{kv}-\delta_{ku})e^{2(\beta_v-\beta_u)}-c_k\\
            &=\sum_{(u,k)\in E}\theta_{(u,k)}^2e^{2(\beta_k-\beta_u)} - \sum_{(k,v)\in E}\theta_{(k,v)}^2e^{2(\beta_v-\beta_k)}-c_k\\
            &=\sum_{(u,k)\in E}\theta_{(u,k)}^2\alpha_k^2\alpha_u^{-2} - \sum_{(k,v)\in E}\theta_{(k,v)}^2\alpha_v^2\alpha_k^{-2}-c_k\\
            &=\left [ \tilde{B}(T_\alpha \theta)^2\right ]_k-c_k\,.
        \end{aligned}
    \end{equation}
    Therefore,
    \begin{equation}
        \begin{aligned}
            \nabla_\beta \Fc(\beta)=0&\iff \left [ \tilde{B}(T_\alpha \theta)^2\right ]_k=c_k \ \forall k\\
            &\iff \tilde{B}(T_\alpha\theta)^2=c\,,
        \end{aligned}
    \end{equation}
    which is the definition of $T_\alpha\theta\in \mathcal H(c)$ (\Cref{def:invariant_set}).
\end{proof}

We now define another subset of the parameter space, extending the set of circulating parameters in \Cref{def:circulating-parameter}.

\begin{definition}[Anchored parameter]\label{def:anchored}
A parameter configuration $\theta\in\Theta$ is \emph{anchored} if every hidden neuron is connected to $V_I\cup V_O$ by a path of nonzero-weight edges in the \emph{undirected graph underlying} $G_\theta$. 
\end{definition}

It follows that every circulating parameter is anchored, since directed input-output paths are, in particular, undirected paths. 

\begin{lemma}\label{lem:F_c_strictly_convex}
    Let $c\in \mathbb R^{|\tilde V|}$.
    $\Fc$ is strictly convex if and only if $\theta$ is anchored.
\end{lemma}
\begin{proof}

Let us write the potential $\Fc$ in vector form.
\[
\Fc(\beta) = \frac{1}{2}\sum_{e \in E}\theta_e^2 e^{2(\tilde{B}^\top\beta)_e} - c^\top\beta = \frac{1}{2}\lVert\exp(\tilde{B}^\top\beta)\odot\theta\rVert^2 -   c^\top\beta.
\]
We study the strict convexity of $\Fc$ by computing its Hessian matrix and showing when it is positive definite.

First, from the proof of \Cref{lem:crit_points} we have that the gradient of $\Fc$ is
\[
\nabla_\beta  \Fc(\beta)  = \tilde{B}(\exp(2 \tilde{B}^\top\beta)\odot\theta^2) - c= \tilde{B}((T_\alpha\theta)^2) - c,
\]
where $\alpha = \exp(\beta)$ and the exponential of the vector $\tilde{B}^\top\beta$ is element-wise.
The Hessian matrix at $\beta$ is
\begin{align}\label{eq:hessian}
    \mathrm{Hess}_\beta(\Fc)(\beta)&= 2 \tilde{B}\mathrm{diag}(\exp(2 \tilde{B}^\top\beta) \odot \theta^2)\tilde{B}^\top  \\
    &= 2 \tilde{B}\mathrm{diag}(\exp(\tilde{B}^\top\beta)\odot\theta) (\tilde{B}\mathrm{diag}(\exp(\tilde{B}^\top\beta)\odot\theta))^\top\\
    &=2 \tilde{B}_{T_\alpha\theta}\tilde{B}_{T_\alpha\theta}^\top, 
\end{align}
where $\tilde{B}_\theta$ denotes the incidence matrix of the neural network graph with edges weighted by $\theta$, i.e., $\tilde{B}_{\theta}:= \tilde{B}\mathrm{diag}(\theta)$.

\Cref{eq:hessian} shows that at every point $\beta$, $\mathrm{Hess}(\Fc)$ can be written as a product of matrices of the form $AA^\top$, so it is always positive semidefinite and $\Fc$ is convex.

To prove strict convexity, we need to check when $\mathrm{Hess}(\Fc)(\beta)$ is positive definite, which, given that it is positive semidefinite, amounts to showing that it has a trivial kernel, or $\dim \ker \mathrm{Hess}(\Fc)(\beta)=0$.

To compute the dimension of the kernel of the Hessian, we directly employ the computations carried out in the proof of Theorem 2 in \cite{nurisso2025}, where the rank of the Jacobian of the invariant set $J(\theta)=2\tilde{B}\mathrm{diag}(\theta)=2 \tilde{B}_{\theta}$ is explicitly computed.

Let $\mathcal{E}(\theta)$ be the set of edges that are assigned zero weight by $\theta$, and let $G_{-\mathcal{E}(\theta)}$ be the graph $G$ with the edges in $\mathcal{E}(\theta)$ removed.
\cite{nurisso2025} proves that
$\mathrm{rank}\, J(\theta) = |\tilde{V}|-\mathrm{CC}(G_{-\mathcal{E}(\theta)}/V_I\cup V_O)+1$, that is, it is equal to the number of hidden neurons minus the number of connected components ($\mathrm{CC}$) plus one of the graph $G_{-\mathcal{E}(\theta)}$ quotiented by the equivalence relation that puts the input and output neurons in the same equivalence class.

Then, we have that
\begin{align}
\dim\ker \mathrm{Hess}(\Fc)(\beta)  &= \dim\ker\tilde{B}_{T_\alpha\theta}\tilde{B}_{T_\alpha\theta}^\top \\
&= \dim \ker \tilde{B}_{T_\alpha\theta}^\top \\
&= \dim (\mathrm{Im}\, \tilde{B}_{T_\alpha\theta} )^\perp\\
&=|\tilde{V}|-\mathrm{rank}\, \tilde{B}_{T_\alpha\theta} \\
&=|\tilde{V}|-\mathrm{rank}\, J(T_\alpha\theta) \\
&= \mathrm{CC}(G_{-\mathcal{E}(T_\alpha\theta)}/V_I\cup V_O) -1.
\end{align}
Moreover, note that $(T_\alpha\theta)_{(u,v)}=0$ if and only if $\theta_{(u,v)}=0$, that is $\mathcal{E}(T_\alpha\theta) = \mathcal{E}(\theta)$.
Therefore,
\[
\dim\ker \mathrm{Hess}(\Fc)(\beta) =\mathrm{CC}(G_{-\mathcal{E}(\theta)}/V_I\cup V_O) -1,
\]
which does not depend on $\beta$ but only on $\theta$.
We now see that the kernel is trivial if and only if the graph $G_{-\mathcal{E}(\theta)}/V_I\cup V_O$ has only one connected component, when seen as an undirected graph.
Since inputs and outputs are collapsed together, this is equivalent to saying that every hidden node is connected by an undirected path to either $V_I$ or $V_O$, i.e., $\theta$ is anchored.
This means that
\[
\theta \text{ anchored} \iff \forall \beta,\ \dim\ker \mathrm{Hess}(\Fc)(\beta) =0 \iff \Fc \text{ is strictly convex}.
\]

\end{proof}

After studying convexity, we now turn to the coercivity of $\Fc$, which ensures the existence of a single minimum.
\begin{definition}
    A continuous function $f:\R^n \to\mathbb R$ is \textit{coercive} if
    \[
        \lim_{\|x\|\to \infty}f(x) = +\infty
    \]
\end{definition}

\begin{lemma}\label{lem:circulating_implies_coercivity}
    Let $\theta\in\Tcirc$ be circulating and $c\in\R^{|\tilde{V}|}$, then $\Fc(\beta)$ is coercive as a function of $\beta$.
\end{lemma}
\begin{proof}
    Since $\theta$ is circulating, we can define
    \[
        \epsilon:=\underset{\substack{(u,v)\in E\\ \theta_{(u,v)}\neq 0}}{\min}|\theta_{(u,v)}|>0\,.
    \]
    Let $w$ be among the maximally rescaled neurons by $\beta$, $w\in\operatorname*{arg max}_{k\in\tilde V}|\beta_k|$, so that $|\beta_w|=\|\beta\|_\infty$.    
    Writing $\Fc(\beta)=\tfrac12\sum_{(u,v)\in E}\theta_{(u,v)}^2 e^{2(\beta_v-\beta_u)}-c^\top\beta$ and discarding all summands except those on an input-output path $p=(u_1,\dots,u_l=w,\dots,u_L)$, with nonzero weights w.r.t $\theta$, passing through $w$ (which exists since $\theta$ is circulating),
    \begin{align}        
        \Fc(\beta)&\geq \frac{1}{2}\sum_{k=1}^{L-1} \theta_{(u_k,u_{k+1})}^2 e^{2(\beta_{u_{k+1}}-\beta_{u_{k}})}-c^\top\beta\\         
        &\geq \frac{\epsilon^2}{2}\left(\sum_{k=1}^{l-1}e^{2(\beta_{u_{k+1}}-\beta_{u_k})}+\sum_{h=l}^{L-1}e^{2(\beta_{u_{h+1}}-\beta_{u_h})}\right)-c^\top\beta,\label{eq:pre_AMGM}
    \end{align}
    where the term $-c^\top\beta$ can be bounded by $-c^\top\beta \geq -\norm{c}\norm{\beta}$.

    The sums in \Cref{eq:pre_AMGM} are composed of positive terms only, so by the AM-GM inequality $\sum_{i=1}^n x_i \geq n (\prod_{i=1}^n x_i)^{\frac{1}{n}}$:
    \begin{align}
            \Fc(\beta)&\ge \frac{{\epsilon}^2}{2} \left ( (l-1)\left(\prod_{k=1}^{l-1} e^{2(\beta_{u_{k+1}}-\beta_{u_{k}})} \right)^{\frac{1}{l-1}}+(L-l) \left(\prod_{k=l}^{L-1} e^{2(\beta_{u_{k+1}}-\beta_{u_{k}})} \right )^{\frac{1}{L-l}}\right) - \norm{c}\norm{\beta}\\
            &= \frac{{\epsilon}^2}{2} \left ( (l-1)e^{\frac{2}{l-1}\beta_{w}} + (L-l)e^{-\frac{2}{L-l}\beta_w}  \right ) - \norm{c} \norm{\beta}, \label{eq:derivation_coercive}
    \end{align}
    where the equality follows from the exponents telescoping and $\beta_v = 0$ for $v\in V_I\cup V_O$.
    Both $(l-1)$ and $(L-l)$ are greater than or equal to 1 and less than or equal to $|\tilde{V}|$.
    Depending on the sign of $\beta_w$, one of the two exponents in \Cref{eq:derivation_coercive} equals $\tfrac{2}{l-1}|\beta_w|$ or $\tfrac{2}{L-l}|\beta_w|$, each $\geq \tfrac{2}{|\tilde V|}|\beta_w|$. 
    Retaining the dominant term,
    \[
        \Fc(\beta) \ge\frac{{\epsilon}^2}{2}\,e^{\frac{2}{|\tilde V|}|\beta_w|}-\norm{c}\norm{\beta}\, = \frac{{\epsilon}^2}{2}\,e^{\frac{2}{|\tilde V|}\norm{\beta}_\infty}-\norm{c}\norm{\beta}.
    \]
    Since norms in finite-dimensional vector spaces are equivalent, we have that $\norm{\beta}_\infty \geq \tfrac{1}{\sqrt{|\tilde{V}|}}\norm{\beta}$ and thus
    \[
    \Fc(\beta) \ge \frac{{\epsilon}^2}{2}\,e^{\frac{2}{|\tilde V|^{3/2}}\norm{\beta}}-\norm{c}\norm{\beta} := \psi(\norm{\beta})
    \]
    Setting $r:=\norm{\beta}$, $\psi(r)$ goes to $+\infty$ for $r\to +\infty$, resulting in $F^\theta_c$ being coercive.
\end{proof}

\begin{lemma}\label{lem:st-cvx_coerc_implies_circulating}
    If, for all $c\in\R^{|\tilde{V}|}$, $\Fc$ is strictly convex and coercive, then $\theta$ is circulating.
\end{lemma}
\begin{proof}
    Suppose that for all $c\in\R^{|\tilde{V}|}$, $\Fc$ is strictly convex and coercive.
    By \Cref{lem:F_c_strictly_convex}, $\theta$ is anchored.
    Assume that $\theta$ is not circulating.
    Then, there exists $v$ such that $\theta_v^-=0$ or $\theta_v^+=0$.
    Assume $\theta_v^-=0$.
    Then if $c_v<0$ and $\beta=(0, \dots, 0, \beta_v, 0, \dots, 0)$, we have:
    \[
        \lim_{\beta_v\to-\infty}\Fc(\beta)= \lim_{\beta_v\to-\infty} \frac{1}{2}\sum_{u:(u,v)\in E}\theta_{(u,v)}^2 e^{2\beta_v} - c_v\beta_v = -\infty,
    \]
    and thus $\Fc$ is not coercive, a contradiction.
    If $\theta^+_v=0$, the same argument can be adapted with $c_v=0$ and $\beta_v \to +\infty$.
\end{proof}

Combining \Cref{lem:circulating_implies_coercivity,lem:F_c_strictly_convex,lem:crit_points,lem:st-cvx_coerc_implies_circulating}, and recalling that $\Fc$ is smooth, we obtain:
\begin{equation}
    \begin{aligned}
        \theta \text{ is circulating }
        &\iff \forall c\in\R^{|\tilde{V}|}, \Fc \text{ is strictly convex and coercive in }\beta \\
        &\iff \forall c\in\R^{|\tilde{V}|}, \Fc \text{ has a single minimum $\beta^*(c)$ that is a critical point}\\
        &\iff \forall c\in\R^{|\tilde{V}|}, \exists ! \alpha=\exp(\beta^*(c)), T_\alpha \theta\in \mathcal H(c) \,,
    \end{aligned}
\end{equation}
which concludes the proof of \Cref{thm:unique_rescaling}.

\subsubsection{Computing the rescaling to any invariant set}
Knowing when a unique rescaling of a parameter $\theta$ to some invariant set $\Hcirc(c)$ exists, we now turn to finding it algorithmically.
First, due to the problem's good properties (strict convexity, coercivity; see \Cref{lem:F_c_strictly_convex,lem:circulating_implies_coercivity}), gradient-based optimization is a viable approach.
However, we can adopt a coordinate descent strategy that eliminates the need for hyperparameter tuning.
The idea is that, given a single hidden neuron $v\in\tilde{V}$, we can compute exactly the rescaling that balances $v$ to the desired $c_v\in\R$. 
\begin{lemma}[Coordinatewise optimality]\label{lem:coordinate_optim}
    Let $\theta \in \Theta$ be a circulating parameter, $c\in \mathbb R^{|\tilde V|}$ be a balance vector and $v\in \tilde V$ be a hidden neuron.
    Then, fixing all other rescalings, that is, $\alpha=(1,\dots,1,\alpha_v, 1, \dots, 1)$, we have:
    \[
        [\tilde{B}(T_\alpha \theta)^2]_v=c_v\Leftrightarrow\alpha_v = \sqrt{\frac{c_v + \sqrt{\Delta_v}}{2\|\theta^+_v\|^2}}
    \]
    where
    \[
        \Delta_v = c_v^2 + 4 \|\theta^+_v\|^2\|\theta^-_v\|^2.
    \]
\end{lemma}
\begin{proof}
    Solving the balance equation at neuron $v$ for $\alpha_v$:
    \begin{equation}
        \begin{aligned}
            \sum_{(u,v)\in E}\theta_{(u,v)}^2\alpha_v^2 - \sum_{(v,w)\in E}\theta_{(v,w)}^2\alpha_v^{-2} = c_ v &\Leftrightarrow \alpha_v^4 \sum_{(u,v)\in E}\theta_{(u,v)}^2 - \alpha_v^2 c_v - \sum_{(v,w)\in E}\theta_{(v,w)}^2 = 0\\
            &\Leftrightarrow \alpha_v^4 \|\theta^+_v\|^2 - \alpha_v^2 c_v - \|\theta^-_v\|^2 = 0\,,
        \end{aligned}
    \end{equation}
    which is a degree $2$ polynomial equation in $\alpha_v^2$, whose discriminant is:
    \begin{equation}
        \begin{aligned}
            \Delta_v = c_v^2 + 4 \|\theta^+_v\|^2\|\theta^-_v\|^2\geq c_v^2\geq 0
        \end{aligned}
    \end{equation}
    and whose unique positive solution is the one written above.
\end{proof}

In \Cref{lem:coordinate_optim}, the rescaling found for a particular neuron depends only on its immediate neighbors in the computational graph.
This means we can compute the desired rescaling for multiple neurons in parallel, as long as they form an independent set in $G$ (viewed as an undirected graph); that is, no edge connects them. 
This leads to the proposed \Cref{alg:rescaling}.

\begin{algorithm}
    \caption{Rescaling to $\Hcirc(c)$}\label{alg:rescaling}
    \textbf{Input:} circulating parameter $\theta_0$, $c\in \mathbb R^{|\tilde V|}$, threshold $\epsilon>0$.\\
    \textbf{Output:} sequence $\theta^{(k)}$ with $\theta^{(k)}\to\bar{\theta} \in \Hcirc(c)$.
    \begin{algorithmic}
        \State Initialize $\theta^{(0)} \gets \theta_0$
        \While{$\|\tilde{B}(\theta^{(k)})^2-c\|>\epsilon$}
            \State $\alpha^{(k)} \gets 1 \in \mathbb R^{|\tilde V|}$
            \State Select an independent set $S^{(k)}\subset \tilde V$
            \For{$w\in S^{(k)}$}
                \State $\Delta_w^{(k)}\gets c_w^2 + 4 \|{\theta_w^{+}}^{(k)}\|^2\|{\theta_w^{-}}^{(k)}\|^2$
                \State $\alpha^{(k)}_w \gets\sqrt{\frac{c_w + \sqrt{\Delta_w^{(k)}}}{2\|{\theta_w^{+}}^{(k)}\|^2}}$
            \EndFor
            \State $\theta^{(k+1)}\gets T_{\alpha^{(k)}}\theta^{(k)}$
        \EndWhile
    \end{algorithmic}
    \textbf{Note:} The selection of $S^{(k)}$ must ensure that there exists $M\in \mathbb N$ such that each neuron is in $S^{(k)}$ at least once every $M$ iterations; i.e., neurons must be selected with non-vanishing frequency.
\end{algorithm}

\begin{proposition}\label{prop:algo_convergence}
Let $\theta_0\in\Tcirc$ and $c\in\R^{|\tilde V|}$. 
Suppose that each block $S^{(k)}\subseteq\tilde V$ is an independent set of nodes in $G$ and that there exists $M\in\mathbb N$ such that every hidden neuron belongs to $S^{(k)}$ at least once in every $M$ consecutive iterations. Then the iterates of \Cref{alg:rescaling} converge
to $T_{\alpha^*(c,\theta_0)}\theta_0$, the unique rescaling of $\theta_0$ to
$\Hcirc(c)$ of \Cref{thm:unique_rescaling}. In particular, the stopping criterion is
met after finitely many iterations for every $\epsilon>0$.
\end{proposition}

\begin{proof}
Write $\theta^{(k)}=T_{\exp(\beta^{(k)})}\theta_0$ with $\beta^{(0)}=0$ and
$\beta^{(k+1)}=\beta^{(k)}+\log\alpha^{(k)}$, and set $F:=F^{\theta_0}_c$, which is
smooth, strictly convex (\Cref{lem:F_c_strictly_convex}) and coercive
(\Cref{lem:circulating_implies_coercivity}). Since
$F^{T_\gamma\theta_0}_c(\beta)=F(\beta+\log\gamma)+\mathrm{const}$, the update of
\Cref{lem:coordinate_optim} applied at $\theta^{(k)}$ solves
$\partial F/\partial\beta_v=0$ at $\beta^{(k)}$, i.e., it is the unique minimization of $F$ in the coordinate $\beta_v$.\newline
If $u\neq v\in S^{(k)}$ are non-adjacent, no edge is incident to both, so $\partial^2 F/\partial\beta_u\partial\beta_v\equiv 0$ by \Cref{eq:hessian}; the restriction of $F$ to the block $(\beta_v)_{v\in S^{(k)}}$ is therefore additively separable. The parallel update minimizes $F$ exactly over the block.
Since $(F(\beta^{(k)}))_k$ is non-increasing, the iterates remain in the sublevel set $B:=\{\beta: F(\beta)\leq F(\beta^{(0)})\}$, which is compact by coercivity and continuity of $F$.
Hence $(\beta^{(k)})_k$ is bounded.\newline
\Cref{alg:rescaling} is a block coordinate descent method using the essentially cyclic rule with uniquely attained block minima.
The map $F$ is smooth and strictly convex on the compact set $B$, so every limit point of $(\beta^{(k)})_k$ is a stationary point of $F$ \citep[Th.~4.1]{tseng2001jootaa}.
By strict convexity, $F$ has exactly one stationary point, its global minimizer $\beta^*$, so $\beta^{(k)}\to\beta^*$. 
By continuity $\theta^{(k)}\to T_{\exp(\beta^*)}\theta_0\in\Hcirc(c)$ (\Cref{lem:crit_points}), which is the unique such point by \Cref{thm:unique_rescaling}.
\end{proof}

\Cref{alg:rescaling} generalizes existing weight-balancing schemes. For $c=0$, the update of \Cref{lem:coordinate_optim} reduces to $\alpha_v=\sqrt{\|\theta_v^-\|/\|\theta_v^+\|}$,
and running \Cref{alg:rescaling} on an MLP with layer-alternating blocks recovers the equi-normalization algorithm of \citet{stock2019equi} for the $\ell^2$ norm, a Sinkhorn--Knopp-style iteration converging to the unique minimal-$\ell_p$-norm parametrization, as well as the multiplicative balancing updates of \citet{saul2023} and \citet{alexos2025pacai}.
While those schemes allow more general norms, our formulation extends them in two directions: the target may be any invariant set $\Hcirc(c)$, not just the balanced one, and the architecture may be a general DAG, with parallel updates organized by independent sets rather than adjacent layer pairs. 
Viewing the update as exact block minimization of the strictly convex and coercive potential $\Fc$ (\Cref{lem:F_c_strictly_convex,lem:circulating_implies_coercivity}) yields a unified convergence proof (\Cref{prop:algo_convergence}) and, through \Cref{thm:unique_rescaling}, an exact characterization of when the target is reachable.

\subsection{Topological structure of the invariant sets}\label{subsec:top_structure}

\Cref{thm:unique_rescaling} tells us that the (circulating) invariant sets all contain the same neural network functions.  
We now show that circulating invariant sets are homeomorphic as topological spaces. 

\begin{proposition}[Circulating invariant set diffeomorphism]
  \label{prop:homeomorphism}
  For every $c,c'\in\R^{|\tV|}$, the circulating invariant sets $\Hcirc(c)$ and $\Hcirc(c')$ are diffeomorphic submanifolds of $\Theta$ via the map
  \[
  \phi_{c \to c'}:\Hcirc(c)\to\Hcirc(c'),\qquad \phi_{c \to c'}(\theta) = T_{\alpha^*(c',\theta)}\theta,
  \]
  where $\alpha^*(c',\theta)$ is the unique rescaling of $\theta$ to $\Hcirc(c')$ of \Cref{thm:unique_rescaling}.
\end{proposition}

\begin{proof}
We assume $\Tcirc$ and $\Hset(c)$ to be equipped with the subspace topology induced by $\Theta\cong \R^{|E|}$.
We define the map $\phi_c:\Tcirc \to \Tcirc$ as the unique rescaling to $\Hcirc(c)$, $\phi_c(\theta)=T_{\alpha^*(c,\theta)}\theta$.
It follows from \Cref{thm:unique_rescaling} that $\mathrm{Im}\, \phi_c = \Hcirc(c)$. Therefore, if we denote with $i_c$ the inclusion map of $\Hcirc(c)$ into $\Tcirc$, we can write $\phi_{c\to c'} = \phi_{c'}\circ i_c$.
Note also that on $\Tcirc$ every point is anchored, so the Jacobian of the invariant set $J(\theta)=2\tilde{B}_{\theta}$ has full rank and $\Hcirc(c)$ is a smooth embedded submanifold of $\Theta$ of dimension $|E|-|\tilde{V}|$ for every $c$.

The map $\phi_{c\to c'}$ is well-defined and bijective due to \Cref{thm:unique_rescaling}, with its inverse being $\phi_{c'\to c}:\Hcirc(c')\to\Hcirc(c)$.
To prove that it is a diffeomorphism, we prove that $\phi_{c\to c'}$ is smooth for any pair $c,c'$. 
Since the inclusion map is smooth, we need to show that $\phi_c$ is smooth for every $c$.
Moreover, applying a fixed rescaling is linear and thus smooth. 
Thus, proving the smoothness of $\phi_c$ amounts to showing that the map is smooth.
\[
\beta^*(c, \theta) = \underset{\beta \in \R^{|\tilde{V}|}}{\operatorname{argmin}}\, F(\beta,c,\theta) = \underset{\beta \in \R^{|\tilde{V}|}}{\operatorname{argmin}}\, \frac{1}{2} \norm{T_{\exp(\beta)}\theta}^2 - c^\top\beta
\]
is smooth in $\theta$.

Given the differentiability of $F$ in all of its arguments, the unique minimum $\beta^*(c,\theta)$ can be characterized implicitly as the solution to the equation $f(\beta,c,\theta):=\nabla_\beta F(\beta,c,\theta)=0$.

\Cref{lem:crit_points} tells us the explicit value of the gradient $f(\beta,c,\theta)=\nabla_\beta F(\beta,c,\theta) = \tilde{B}(T_{\exp(\beta)}\theta)^2 - c$, which is a smooth function in all its arguments.
Its Jacobian matrix $J_{f,\beta}(\beta,c,\theta)$ thus coincides with the Hessian matrix of $F$ w.r.t. $\beta$.
$\theta\in\Tcirc$ is circulating; \Cref{lem:F_c_strictly_convex} tells us that $F(\beta,c,\theta)$ is strictly convex in $\beta$, so its Hessian is positive definite and, in particular, invertible for every $\beta$.

Let $\bar{\beta},\bar c,\bar \theta$ satisfy $f(\bar{\beta},\bar{c},\bar{\theta})=0$. 
Given that the Jacobian matrix $J_{f,\beta}(\bar\beta,\bar c,\bar \theta)$ is invertible, we can apply the implicit function theorem, which tells us that there exists an open set $U$ of $\R^{|\tilde{V}|}\times\R^{|E|}$ containing $(\bar c,\bar \theta)$ such that there exists a unique smooth function $\psi: U\to \R^{|\tilde{V}|}$ such that $\psi(\bar c,\bar \theta) = \bar\beta$ and $f(\psi(c, \theta), c,\theta)=0$ for every $(c,\theta)\in U$.
Since $\psi$ is unique, it follows that $\psi$ must equal the restriction of $ \beta^*$ to the open set $U$.
For every $(c,\theta)$ there exists a neighborhood of $(c,\theta)$ where $\beta^*$ is smooth, and thus $\beta^*$ is smooth.
\end{proof}

\Cref{prop:homeomorphism} tells us that if we focus on the circulating parameters, the training trajectory will live on a space, the invariant set $\Hcirc(c)$, whose topology does not depend on the initialization.
This may appear to contradict the results of \cite{nurisso2024a,nurisso2025}, where the connectedness of the invariant set was shown to depend on the initialization. 
The apparent discrepancy arises because those works consider the full invariant set $\Hset(c)$, which includes parameter configurations with non-circulating parameters, i.e., configurations containing dead neurons.
By contrast, our analysis has so far been restricted to the circulating set $\Tcirc$, which is an open dense subset of $\Theta=\R^{|E|}$. 
By \Cref{prop:eq_cond_no_useless_neuron}, $\Tcirc$ is precisely the complement of the arrangement of subspaces $\bigcup_{v\in\tilde V} \bar{\Theta}_v^+ \cup \bar{\Theta}_v^-$, where $\bar{\Theta}_v^\pm$ denotes the subspace of parameter configurations satisfying $\theta_v^\pm=0$. On these subspaces, neuron $v$ is \emph{dead}, since either all of its incoming or all of its outgoing parameters vanish. Consequently, the initialization dependence observed in \cite{nurisso2024a,nurisso2025} is entirely due to these dead-neuron configurations, which are excluded from $\Tcirc$.

Our analysis has focused on $\Tcirc$ because the orbit structure is the cleanest there (\Cref{thm:unique_rescaling}), but the non-circulating parameters cannot be neglected for several reasons.
First, although $\Theta \setminus \Tcirc$ consists of degenerate configurations where at least one neuron is effectively disconnected from the computation, gradient flow trajectories can generally pass through this locus (see \Cref{sec:traversal_dead-locus}).
Second, whenever the invariant set $\Hset(c)$ has singularities, i.e., subnetwork configurations where some neurons are disconnected from both $V_I$ and $V_O$ \citep{nurisso2025},  these lie in $\Theta \setminus \Tcirc$.

The topological differences among the invariant sets $\mathcal H(c)$ documented in \cite{nurisso2024a,nurisso2025} can be interpreted as follows.  
We may think of the circulating part of the invariant sets, $\Hcirc(c)$, as being homeomorphic for all $c$, but the global topology of $\Hset(c)$ depends on how these circulating pieces are stitched together along the non-circulating locus $\Hset(c) \setminus \Tcirc$, i.e., along subnetworks, which drastically varies with $c$.
We now look at how this happens, zooming in on a single neuron.

\subsubsection{(Non-) Identifiability of subnetworks: spherical fibers}\label{sec:spherical_fibres}

\begin{figure}
    \centering
    \includegraphics[width=0.94\linewidth]{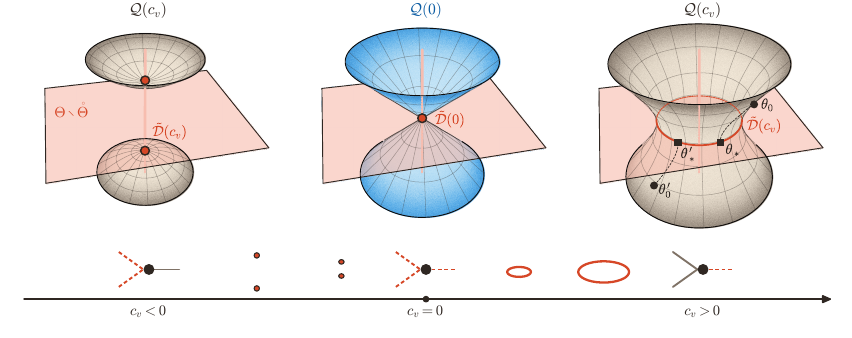}
    \caption{The invariant quadric $\mathcal{Q}(c_v)$ of a single neuron $v$ with two inputs and one output, as $c_v$ changes. In pink, we show the set of non-circulating parameters $\Theta\setminus\Tcirc$ and, highlighted in red, the subset of the dead locus $\tilde{\mathcal{D}}(c_v)$ identified by \Cref{lem:dead_locus_neuron} as the intersection $\mathcal{Q}(c_v)\cap (\Theta\setminus\Tcirc)$. In the right panel, we show two gradient-flow trajectories converging to two different but observationally equivalent parameter configurations.}
    \label{fig:dead_locus}
\end{figure}

Fix a hidden neuron $v\in\tV$, with local parameter space
$\Theta_v=\R^{|\mathcal N^+(v)|}\times\R^{|\mathcal N^-(v)|}$ and weights
$\theta_v=(\theta_v^+,\theta_v^-)$. Its balance equation confines $\theta_v$ to the quadric
\[
  \mathcal{Q}(c_v)\;:=\;\bigl\{(\theta_v^+,\theta_v^-)\in\Theta_v \;\bigm|\; \|\theta_v^+\|^2-\|\theta_v^-\|^2=c_v\bigr\}.
\]
We write $f_v(\cdot;\theta_v):\R^{|\mathcal{N}^+(v)|}\to \R^{|\mathcal{N}^-(v)|}$ defined as $f_v(x;\theta_v)= \theta_v^-\,\sigma\!\bigl((\theta_v^+)^\top x\bigr)$ for the subroutine in the neural network computation that $v$ contributes to, and call $v$ \emph{dead} at $\theta_v$ when $f_v(\cdot;\theta_v)\equiv 0$. 
The parameter configurations realizing this are collected in the
\emph{dead locus} $\mathcal{D}(c_v):=\{\theta_v\in \mathcal{Q}(c_v)\mid f_v(\cdot;\theta_v)\equiv 0\}$.

\begin{proposition}\label{lem:dead_locus_neuron}
Let $v\in\tV$ have in-degree $r^+:=|\mathcal N^+(v)|$ and out-degree
$r^-:=|\mathcal N^-(v)|$. 
If $\theta_v^+=0$ or $\theta_v^-=0$, we have $f_v(\cdot;\theta_v)\equiv 0$ and
\[
  \mathcal{D}(c_v)\;\supseteq\; \tilde{\mathcal{D}}(c_v):=
  \begin{cases}
    S^{r^+-1}\!\bigl(\sqrt{c_v}\bigr)\times\{0\} & \text{ if  } c_v>0,\\[4pt]
    \{(0,0)\} & \text{ if  } c_v=0,\\[4pt]
    \{0\}\times S^{r^--1}\!\bigl(\sqrt{-c_v}\bigr) & \text{ if  } c_v<0,
  \end{cases}
\]
where $S^{n-1}(r)$ is the sphere of radius $r$ in $\R^{n}$. 
\end{proposition}

\begin{proof}
The subroutine $x\mapsto \theta_v^-\,\sigma((\theta_v^+)^\top x)$ vanishes identically when $\theta_v^-=0$ or $\sigma((\theta_v^+)^\top\cdot)\equiv 0$.
For continuous positively homogeneous activation functions, the latter holds when $\theta_v^+=0$, since $\sigma(0)=\lim_{a\to 0} \sigma(ax) = \lim_{a\to 0} a \sigma(x)=0$. 
If we now take into account the balance equation, the condition $\theta_v^-=0$ requires $\|\theta_v^+\|^2=c_v$, non-empty only for $c_v\geq 0$, and gives $S^{r^+-1}(\sqrt{c_v})$, a point when $c_v=0$; the condition $\theta_v^+=0$ requires $\|\theta_v^-\|^2=-c_v$, non-empty only for $c_v\leq 0$. 
\end{proof}

The geometry behind \Cref{lem:dead_locus_neuron} is particularly interesting for our analysis. 
In $\mathcal{Q}(c_v)$ with $c_v\neq 0$, the neuron's death does not correspond to a single parameter but contains a whole sphere of them; the zero subroutine is realized by every $\theta_v$ of radius $\sqrt{|c_v|}$ on the surviving side. 
When $c_v=0$, this sphere contracts to a single point, the only singular point of the quadric.
In \Cref{fig:dead_locus}, we show this by depicting (in red) the dead locus of a single two-input, one-output neuron as $c_v$ changes. 
When $c_v<0$, the dead locus is a 0-dimensional sphere $S^0$ and corresponds to the input weights being 0. 
When $c_v >0$, the dead locus is a 1-dimensional sphere $S^1$ and corresponds to the output weight being 0. 

\begin{remark}[Dead neurons]\label{rem:dead}
We note that in \Cref{lem:dead_locus_neuron}, we only characterize a subset of the dead locus, i.e., $\tilde{\mathcal{D}}(c_v)$, the one induced by the condition $\norm{\theta^+_v} =0$ or $\norm{\theta^-_v}=0$.
In some situations, in fact, the dead locus $\mathcal{D}(c_v)$ can contain other parameters for which the neuron is dead. 
When $\sigma$ is the ReLU activation function $\max(z,0)$, hidden neurons whose inputs come from the outputs of other hidden neurons only receive non-negative inputs; that is, $f_v(\cdot;\theta_v):\R^{|\mathcal{N}^+(v)|}_+\to\R^{|\mathcal{N}^-(v)|}$. 
This can also be identically zero when every component of $\theta^+_v$ is less than or equal to zero \citep{lu2020}, and thus $\mathcal{D}(c_v) \supset \tilde{\mathcal{D}}(c_v)$.   
To keep the discussion general, including other kinds of homogeneous activations such as leaky ReLU where this does not happen, and to fully explore the structure imposed by rescalings alone, we only focus on dead neurons of the form $\theta^+_v=0$ or $\theta^-_v=0$ contained in the locus $\tilde{\mathcal{D}}(c_v)$.
\end{remark}

The single-neuron picture lifts to a more general observation about how \emph{subnetworks} are implemented in the different invariant sets $\Hset(c)$.
In a larger network, a neuron is functionally inactive if it is not connected by directed paths to both $V_I$ and $V_O$; that is, it cannot receive any input or transmit its output.
Inactivity is non-local, so there can be non-dead inactive neurons; however, a subnetwork must always contain at least one dead neuron $v\in \tilde{V}$, represented in $\mathcal{Q}(c_v)$ with $c_v \neq 0$ as a whole sphere of redundant parameters.
Although balance constraints also apply at other neurons, this redundancy can persist in $\Hset(c)$. As we increase the number of dead neurons, thus reducing the size of the implemented subnetwork, the redundant set becomes an increasingly high-dimensional subset of $\Hset(c)$.
On the balanced invariant set $\Hset(0)$, however, having a neuron with $\theta_v^+=0$ necessarily forces $\theta_v^-=0$, and the same subnetwork is represented instead by a single point which, by \cite[Thm.~2]{nurisso2025}, is singular.

This intuition is formalized in the following proposition.
\begin{proposition}\label{prop:subnetwork_h0}
Let $\theta \in \Hset(0)$. 
Let $W_\theta\subseteq \tV$ be the set of hidden neurons that are not connected to both inputs and outputs by a path of nonzero weight with respect to $\theta$. 
Then for every $w\in W_\theta$, $\theta_w^+=0$ and $\theta^-_w=0$, i.e., $\theta_w \in \tilde{\mathcal{D}}(0)$.
\end{proposition}
\begin{proof}
Let $w\in W_\theta$, and recall that $G_\theta$ is the graph $G$ weighted by $\theta$, so any edge with $\theta_e=0$ is removed in $G_\theta$. 
If $w$ is not connected to $V_O$ in $G_\theta$, it means that every directed path of forward edges starting from $w$, $p=(u_1=w,\dots,u_{L_p})$ in $G_\theta$, terminates at a node $u_{L_p} \notin V_O$ with $\theta_{u_{L_p}}^-=0$. 
It holds that $L_p =1$, i.e., $p=(u_1)$ and $\theta^-_w=0$.  
We prove it by contradiction.
If $L_p$ were greater than $1$, then $u_{L_p}\neq w$.
Given that $c_{u_{L_p}}=0$, we have that $\lVert\theta^+_{u_{L_p}}\rVert^2=\lVert\theta^-_{u_{L_p}}\rVert^2=0 \implies \theta^{+}_{u_{L_p}}=0$.
All edges coming into $u_{L_p}$ have zero weight.
This means that $u_{L_p}$ cannot belong to a path in $G_\theta$ starting from $w$, a contradiction.
We proved that $\theta^-_w=0$ which, again by $c_w=0$, means that also $\theta^+_w=0$.
If we apply the same steps to all nodes $w$ not connected to $V_I$ in $G_\theta$, considering backward paths instead of forward paths, we find that $\theta_w^+=0$, which, by $c_w=0$, implies $\theta_w^-=0$.
\end{proof}

Overall, taking a ``slice'' of the parameter space by restricting ourselves to an invariant set $\Hset(c)$ removes the non-identifiability caused by the rescaling symmetries. 
Then, balancing its parameters, i.e., taking $c_v=0\ \forall v\in \tilde{V}$, further collapses an additional continuous set of observationally equivalent parameters, corresponding to different realizations of subnetworks embedded in $G$. 
In taking this last step, however, we pay the cost of passing from a generically smooth manifold $\Hset(c)$ to a singular set $\Hset(0)$.

Note that, in general, $\Hset(0)$ is not fully identifiable because other symmetries, such as neuron permutation (see also Remark~\ref{rem:dead}), still leave $\Hset(0)$ containing observationally equivalent parameters.

The special role of $\Hset(0)$ stems from the fact that $\Hset(0)$ is, among the invariant sets, the ``right'' quotient space of the parameter space under the rescaling action.
In the next section, we make this precise using the powerful tools of geometric invariant theory (GIT).

\subsection{The balanced invariant set as the GIT quotient}\label{subsec:git_quotient}

To show the special role of $\Hset(0)$, we need to recall the real Kempf--Ness theorem of \citet{richardson1990} in the form given by \citet{bohm2017}, which extends aspects of GIT to the real setting, where our rescaling symmetry is a natural application of the general theory.
We first derive some properties of the rescaling action that allow us to apply their results verbatim.

In the previous sections, we have implicitly written the rescaling action of $\groupG$ over $\Theta$ through the group representation $\rho:\groupG\to \mathrm{GL}(\Theta)$,
\begin{equation}\label{eq:representation}
\rho(\alpha)=\operatorname{diag}\bigl(\exp(\tilde B^\top\log\alpha)\bigr),
  \qquad T_\alpha\theta=\rho(\alpha)\,\theta.
\end{equation}

\begin{lemma}\label{lem:git_faithful}
$\rho$ is a faithful representation of $\groupG$.
\end{lemma}

\begin{proof}
The fact that $\rho$ is a homomorphism follows from
\[\exp(\tilde B^\top\log(\alpha_1\odot\alpha_2))=\exp(\tilde B^\top\log\alpha_1)\odot\exp(\tilde B^\top\log\alpha_2).\]
For injectivity, $\rho(\alpha_1)=\rho(\alpha_2)$ forces
$\tilde B^\top(\log\alpha_1-\log\alpha_2)=0$, i.e., $\log\alpha_1-\log\alpha_2\in\ker\tilde B^\top$.
By \citet[Thm.~2]{nurisso2025}, $\dim\ker\tilde B^\top=\mathrm{CC}\bigl(G/(V_I\cup V_O)\bigr)-1$.
This is zero because in $G$ every $v\in \tilde{V}$ belongs to an input-output path and thus $\mathrm{CC}\bigl(G/(V_I\cup V_O)\bigr)=1$. 
Hence $\log\alpha_1-\log\alpha_2=0 \implies \alpha_1=\alpha_2$.
\end{proof}

With a slight abuse of notation, we write $\groupG$ to denote its image $\rho(\groupG)$, a closed subgroup of $\mathrm{GL}(\Theta)$, as it is the image of the linear closed subspace $\mathrm{Im}\,\tilde{B}^\top$ under the homeomorphism $v\mapsto \mathrm{diag}(\exp(v))$.

We say that a closed subgroup $\groupG\subseteq \mathrm{GL}(\Theta)$ is a real reductive Lie group if there exists a scalar product $\langle \cdot , \cdot \rangle$ on $\Theta$ such that $\groupG = K \cdot \exp(\mathfrak{p})$, where $K := \groupG\,  \cap\, O(\Theta, \langle\cdot,\cdot\rangle)$, $\mathfrak{p} := \mathfrak{t}\, \cap\, \mathrm{Sym}(\Theta, \langle \cdot , \cdot\rangle)$, $\mathfrak{t}$ denotes the Lie algebra of $\groupG$, and $\exp : \mathfrak{gl}(\Theta ) \to \mathrm{GL}(\Theta)$ the Lie exponential map.

\begin{lemma}\label{lem:git_reductive}
$\groupG$ is a real reductive Lie group with respect to the Euclidean inner product on $\Theta$, with $K=\{I\}$.
\end{lemma}
\begin{proof}
First, since all matrices in $\groupG$ are diagonal with positive entries, we have $K=\groupG\cap O(\Theta)=\{I\}$. 
The Lie algebra of $\groupG$ can be obtained as the span of the tangent vectors at the identity $\dfrac{\dd}{\dd\alpha_v}\bigg|_{\alpha=1}\rho(\alpha)$, which is equal to the space of diagonal matrices 
\[
\mathfrak t=\operatorname{span}\{\operatorname{diag}(\tilde B_v)\}_{v\in\tV},
\] 
where $\tilde B_v$ is the $v$-th row of $\tilde B$.
This means that $x \in \mathfrak{t} \iff x =\mathrm{diag}(\tilde{B}^\top\beta)$ for some $\beta\in\R^{|\tilde{V}|}$. 
Given that $\mathfrak t$ is made of diagonal matrices, it also holds that $\mathfrak t\subset\operatorname{Sym}(\Theta)$ and thus $\mathfrak{p}=\mathfrak{t}$.
Thus, we can see from \Cref{eq:representation}, that
$\groupG=K\exp(\mathfrak t)$ with $K$ containing only the identity.
\end{proof}

We call $\theta\in\Theta$ a \emph{minimal vector} if it is closest to the origin within its orbit, $\|\theta\|\leq\|T_\alpha\theta\|$ for all $\alpha\in\groupG$.
Note that for some orbits this may not exist.
Let $\mathcal M$ be the set of minimal vectors. 
We can prove that minimality corresponds exactly to the balance over all hidden neurons.
The analogous statement for deep linear networks is \citet[Thm.~1]{lindsey2025}.
\begin{lemma}\label{lem:git_minimal}
$\mathcal M=\Hset(0)$.
\end{lemma}

\begin{proof}
Writing $\alpha=\exp(\beta)$ we have $\tfrac12\|T_\alpha\theta\|^2=F^\theta_0(\beta)$, the
potential \eqref{eq:potential_in_beta} at $c=0$. Hence $\theta\in\mathcal M$ iff $\beta=0$
minimizes $F^\theta_0$ over $\R^{|\tV|}$. 
The map $F^\theta_0$ is smooth and convex as its Hessian, computed in \Cref{lem:F_c_strictly_convex}, is positive semidefinite at every
$\beta$. 
Therefore, $\beta=0$ is a global minimizer if and only if it is a critical point, and by \Cref{lem:crit_points} $\nabla F^\theta_0(0)=\tilde B\theta^2$. 
Therefore $\theta\in\mathcal M\iff\tilde B\theta^2=0\iff\theta\in\Hset(0)$.
\end{proof}

We now adapt the main result in \cite{bohm2017}\footnote{Note that, because our group is abelian, the statement we invoke is already contained in \citet{richardson1990}.} to our case.  

\begin{theorem}[\cite{bohm2017}, Thm.~1.1, Cor.~6.4]\label{thm:git_kempfness}
Let $\theta\in\Theta$.
\begin{enumerate}
  \item[(i)] The orbit $\orb\theta$ is closed if and only if it meets $\Hset(0)$, in which case $\orb\theta\cap\Hset(0)$ is a single point. Furthermore, this point is the minimal vector in $T\theta$.
  \item[(ii)] If $\orb\theta$ is not closed, there exists $\beta\in\R^{|\tV|}$ such that
  $\theta'=\lim_{t\to\infty}\mathrm{diag}(\exp\bigl(t\,\tilde B^\top\beta\bigr))\theta$ exists and
  $\orb{\theta'}$ is closed.
  \item[(iii)] The closure of every orbit contains exactly one closed orbit.
\end{enumerate}
\end{theorem}

Part (i) strengthens the minimum-norm property: a balanced representative is not only a minimal vector but the \emph{unique} point of $\Hset(0)$ in its orbit. 
Parts (ii) and (iii) describe what happens outside $\Hset(0)$: an orbit that does not meet $\Hset(0)$ has no minimal vector, but any parameter configuration inside it can be brought to a closed orbit by a one-parameter family of rescalings.

\Cref{thm:git_kempfness} allows us to define the right notion of quotient in this setting. 
The \emph{categorical} (or GIT) quotient
$\Theta/\!\!/\groupG$ is the set of closed orbits equipped with the topology induced by the surjection
$\pi:\Theta\to\Theta/\!\!/\groupG$ that maps each $\theta$ to the unique closed orbit in
$\overline{\orb\theta}$; by \Cref{thm:git_kempfness}(iii) this is well defined. 

To see why this is useful, observe that a half-dead neuron ($\theta_v^-=0,c_v>0$) and the fully dead configuration ($\theta_v^-=0,\theta_v^+=0$) both encode the zero subroutine, yet they sit on distinct orbits: the former non-closed, with $\theta_v=(0,0)$ in its closure. 
The GIT quotient collapses every orbit to the unique closed orbit in its closure (\Cref{thm:git_kempfness}(iii)), mapping these observationally equivalent configurations into a single point.
This clarifies why we need $\Theta/\!\!/\groupG$ instead of the naive orbit space $\Theta/\groupG$.

\begin{figure}
    \centering
    \includegraphics[width=0.95\linewidth]{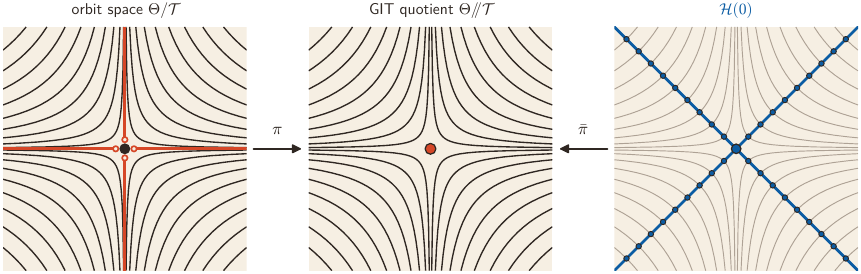}
    \caption{Orbit structure of a single neuron with one input and one output. In the left panel, we show the space of orbits under rescaling, with the four non-closed orbits corresponding to configurations where the neuron has $\theta^+=0$ or $\theta^-=0$ highlighted in red. In the middle panel, we depict the GIT quotient, i.e., the space of closed orbits, where the non-closed orbits are mapped to the orbit of the origin. In the right panel, the balanced invariant set $\mathcal{H}(0)$ is depicted as the set of minimal-norm representatives of the closed orbit.}
    \label{fig:git_quotient}
\end{figure}

The next result, adapted from \cite{richardson1990}, tells us that the GIT quotient of the parameter space under the rescaling action is topologically equivalent to the balanced invariant set, establishing it as the one among the invariant sets that most closely resembles the functional geometry of the neural network (i.e., the \textit{neuromanifold}~\cite{marchetti2025invitation}).
\begin{theorem}\label{thm:git_homeo}
The GIT quotient $\Theta/\!\!/\groupG$ is homeomorphic to the balanced invariant set $\Hset(0)$ through the map $\bar{\pi}:=\pi|_{\Hset(0)}:\Hset(0)\to\Theta/\!\!/\groupG$.
\end{theorem}

\begin{proof}
We prove that $\bar{\pi}$ is a bijective, continuous, and closed map, which implies that $\bar{\pi}$ is a homeomorphism.

\emph{Bijection.} By \Cref{lem:git_minimal,thm:git_kempfness}(i), every $\theta\in\Hset(0)$
lies on a closed orbit meeting $\Hset(0)$ only at $\theta$, so $\bar{\pi}$ is injective; and
every closed orbit meets $\Hset(0)$, so $\bar{\pi}$ is surjective.

\emph{Continuity.} $\bar{\pi}$ is a restriction of $\pi$, which is continuous by definition of the quotient topology.

\emph{Closedness.} \citet[Prop.~4.8]{bohm2017} tells us that there exists an integer $L$ and a map $\Phi:\Theta\to\R^L$ such that $\Phi$ is
\begin{itemize}
    \item continuous;
    \item $\groupG$-invariant i.e., $\Phi(T_\alpha\theta)=\Phi(\theta)$, for all $\theta,\alpha$;
    \item separating closed orbits, i.e., $\Phi(\theta)\neq\Phi(\theta')$ if $T\theta\neq T\theta'$ and $T\theta, T\theta'$ are closed;
    \item proper on minimal vectors: by \citet[Lem.~5.3]{bohm2017}, there exists a constant $C>0$ such that $\|\theta\|\leq C\|\Phi(\theta)\|$ for all $\theta\in\Hset(0)$ ($\Hset(0)$ is the set of minimal vectors). Thus $\Phi|_{\Hset(0)}$ is proper, i.e., $(\Phi|_{\Hset(0)})^{-1}(K)$ is compact for every compact $K\subseteq\R^L$, since it is closed, by continuity of $\Phi$ and closedness of $\Hset(0)$, and bounded, by the inequality.
\end{itemize}

Let $A\subseteq\Hset(0)$ be closed.
By definition of the quotient topology, it suffices to show that $\pi^{-1}(\bar{\pi}(A))$ is closed. 
Take $(\theta^{(n)})_n$ such that $\theta^{(n)}\to\bar\theta$ with  $\theta^{(n)}\in\pi^{-1}(\bar{\pi}(A))$. 
We need to prove that $\bar{\theta} \in \pi^{-1}(\bar{\pi}(A))$.

Since $\theta^{(n)}\in\pi^{-1}(\bar{\pi}(A))$, the unique minimal vector of the closed orbit contained in $\overline{T\theta^{(n)}}$ belongs to $A$. 
Denote it by $\eta^{(n)}\in A$.

As $\Phi$ is $\mathcal{T}$-invariant and continuous, it is constant on orbit closures, so
$\Phi(\eta^{(n)})=\Phi(\theta^{(n)})\to\Phi(\bar\theta)$. Every converging sequence in a Euclidean space is contained in a closed ball; therefore, the set 
$\{\Phi(\eta^{(n)}) : n\in\mathbb N\}\cup\{\Phi(\bar\theta)\}$ is bounded in $\mathbb R^L$.
By properness of $\Phi|_{\Hset(0)}$, the sequence $(\eta^{(n)})$ is contained in a bounded
subset of $\Hset(0)$. 
Hence, there exists a subsequence $(\eta^{(n_k)})\subset A$ converging to $\bar\eta$. 
Since $A$ is closed and $\eta^{(n_k)}\in A$, we have $\bar\eta\in A$.
Given that $\theta^{(n)}\to \bar{\theta}$, also its subsequence $\theta^{(n_k)}$ converges to $\bar{\theta}$.
Thus, by continuity of $\Phi$, we have that $\Phi(\bar{\eta})=\Phi(\bar{\theta})$.

Since $\Phi$ is $T$-invariant and separates closed orbits, $\Phi(\bar{\eta})=\Phi(\bar{\theta})$ implies that $\bar{\eta}\in \overline{T\bar{\theta}}$.
By \Cref{thm:git_kempfness}(i) and (iii), $\overline{T\bar{\theta}}$ contains a unique closed orbit that intersects $\Hset(0)$ in a single minimal vector, namely $\bar{\eta}$.
Thus $T\bar{\eta}$ is the unique closed orbit contained in $\overline{T\bar{\theta}}$, meaning that $\pi(\bar{\theta}) = T\bar{\eta}=\bar{\pi}(\bar{\eta})$. 
Hence $\bar{\theta} \in \pi^{-1}(\bar{\pi}(\bar{\eta}))\subseteq \pi^{-1}(\bar{\pi}(A))$, which is, therefore, closed.

\end{proof}

\subsection{Numerical experiments}

\begin{figure}[ht]
    \centering

    \begin{subfigure}{0.49\linewidth}
        \centering
        \includegraphics[width=\linewidth]{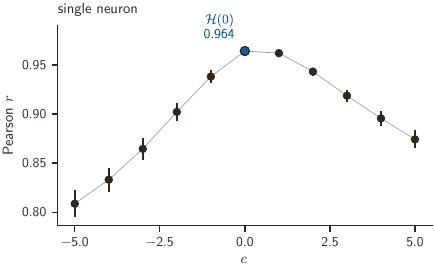}
        \caption{For a single neuron, the \emph{linear} correlation reaches $0.964$ for the balanced set and quickly deteriorates outside of it.}
        \label{fig:exp_random-perturb}
    \end{subfigure}
    \hfill
    \begin{subfigure}{0.4\linewidth}
        \centering
        \includegraphics[width=\linewidth]{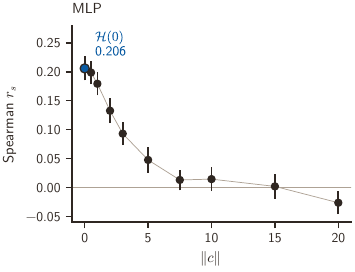}
        \caption{Spearman correlation coefficient versus the norm of $c$, quantifying deviation from the balanced invariant set.}
        \label{fig:exp_random-perturb-mlp}
    \end{subfigure}
    
    \caption{Functional-parametric distance correlations for different invariant sets. $\mathcal H(0)$ shows the best agreement between functional and parametric spaces.}
    \label{fig:exp_random-perturb-comparison}
\end{figure}

As seen in \Cref{subsec:top_structure}, invariant sets other than $\mathcal H(0)$ suffer from higher non-identifiability, as exemplified by spherical dead loci (see \Cref{fig:dead_locus}).
This suggests, extending the dead locus observation, that not all $\mathcal H(c)$ have the same distortion with respect to the functional space.
We report here two experiments supporting this suggestion.

\paragraph{Linear correlation for single neurons.}
In the first experiment, we study single neurons, i.e., shallow networks with a single hidden unit (with bias) of input and output dimensions $d=20$.
The parameters $(\theta^+, \theta^-)$ are initialized uniformly from $\left [-\sqrt \frac{1}{d}, \sqrt \frac{1}{d} \right ]$.
Then, small angles $\kappa^+$ and $\kappa^-$ are sampled, and both $\theta^+$ and $\theta^-$ are randomly rotated such that the angle between the new $\theta^+$ and its original value is $ \kappa^+$, and similarly for $\theta^-$ and $\kappa^-$.
This procedure slightly perturbs the weight vectors while keeping their norms.
Next, we rescale $\theta$ to invariant sets with $c$ varying in $[-5,5]$, and we measure the sum of geodesic distances on the input and output parameter spheres between the original and rotated parameters.
Finally, we measure the functional distance, which is unique since it does not depend on $c$, by sampling $100$ points from the standard Gaussian law $\mathcal N(0,1)$ and measuring the $\ell_1$ norm of the difference vector.
Repeating for $100$ different angles $100$ times ($10{,}000$ total experiments for a single $c$), we evaluate the linear fit with Pearson's correlation coefficient; results are reported in \Cref{fig:exp_random-perturb}, where we see that $\mathcal H(0)$ has the highest correlation and that increasing or decreasing $c$ deteriorates the alignment.

\paragraph{Deviation from $\mathcal H(0)$ in MLPs.}
For the second experiment, we turn to MLPs with a $20$-dimensional input, two layers of $10$ hidden neurons, and a $20$-dimensional output.
We adopt a similar strategy to that in the single-neuron experiment, with an adapted setup.
Since we cannot sample rotations due to between-layer entanglement, we perturb weights via small Gaussian noise.
We measure the parametric distance using the Euclidean distance.
Finally, we report results as deviations from $\mathcal H(0)$ by computing the norm of $c$.
As shown in \Cref{fig:exp_random-perturb-mlp}, stepping away from $\mathcal H(0)$ again degrades the correlation.

\section{Learning dynamics on the invariant sets}\label{sec:dynamics}

\Cref{sec:structure} showed that the invariant sets have homeomorphic circulating parts and differ in their non-circulating part, where a dead neuron is a sphere on $\Hset(c)$ and a single singular point on $\Hset(0)$.
This section shows that even where they are homeomorphic, invariant sets are not equivalent.
On circulating parameters, every $\Hset(c)$ carries the same loss landscape, but with a different metric. 
The inputs (or outputs, depending on the sign of $c_v$) of each neuron become stiffer as $|c_v|$ grows, and the speed of learning may be impaired (\Cref{sec:speed_limit}).
Gradient flow can make a neuron parameter $\theta_v$ escape from $\tilde{\mathcal{D}}(c_v)$ only when $c_v\neq 0$.
On $\Hset(0)$ the dead locus $\tilde{\mathcal D}(0)$ is absorbing.

Throughout this section, $L(\theta)=\frac1N\sum_{n=1}^N\ell\bigl(f(x^{(n)};\theta),y^{(n)}\bigr)$ is an empirical loss on a batch of $N$ samples, with $\ell$ differentiable in its first argument.
For a hidden neuron $v\in\tV$ and a sample $n$, we write:
\begin{itemize}
  \item $x_{v,n}\in\R^{|\mathcal N^+(v)|}$ for the vector of values received by $v$, i.e., the activations of its in-neighbors;
  \item $z_{v,n}=\langle\theta_v^+,x_{v,n}\rangle$ for its pre-activation;
  \item $\chi_{v,n}\in\R^{|\mathcal N^-(v)|}$ for the backward signal, i.e., the total derivative at its out-neighbors, $(\chi_{v,n})_w=\partial\ell_n/\partial z_{w,n}$, where for an output neuron $z_w$ is the output itself.
\end{itemize}
We write $g_v^\pm:=\partial L/\partial\theta_v^\pm$ and $u_v^\pm:=\theta_v^\pm/\norm{\theta_v^\pm}$ to indicate the input/output parameter direction.
The \emph{amplitude} of $v$ is $P_v:=\norm{\theta_v^+}\norm{\theta_v^-}$, an invariant under rescaling of $v$ that vanishes exactly on the dead locus and tells us how active the neuron is.
For ReLU, $\sigma'(0)$ is fixed by convention, and gradient flow is understood in the usual sense for networks with ReLU-type activations, i.e., an absolutely continuous curve with $\dot\theta=-\nabla L(\theta)$ almost everywhere, along which the balance vector is conserved (\Cref{sec:conservation}).

\begin{lemma}\label{lem:neuron_gradient}
For every hidden neuron $v$ of a DAG network,
\begin{equation}\label{eq:input_output_gradient_at_neuron}
  g_v^+=\frac1N\sum_{n=1}^N\sigma'(z_{v,n})\,\langle\theta_v^-,\chi_{v,n}\rangle\,x_{v,n},
  \qquad
  g_v^-=\frac1N\sum_{n=1}^N\sigma(z_{v,n})\,\chi_{v,n}.
\end{equation}
\end{lemma}
\begin{proof}
Fix a sample $n$ and drop the index.
For an out-neighbor $w$ of $v$, the pre-activation $z_w=\sum_{u\in\mathcal N^+(w)}\theta_{(u,w)}a_u$ depends on $\theta_{(v,w)}$ only through the term $\theta_{(v,w)}a_v$, where $a_v=\sigma(z_v)$.
Hence $\partial\ell/\partial\theta_{(v,w)}=a_v\,\partial\ell/\partial z_w=a_v(\chi_v)_w$, which is the second formula.
For the first, back-propagation in reverse topological order gives $\partial\ell/\partial a_v=\sum_{w\in\mathcal N^-(v)}\theta_{(v,w)}\,\partial\ell/\partial z_w=\langle\theta_v^-,\chi_v\rangle$, where $\partial\ell/\partial z_w$ denotes the total derivative (the adjoint variable).
Then 
\[
\partial\ell/\partial\theta_{(u,v)}=\sigma'(z_v)\,(x_v)_u\,\partial\ell/\partial a_v.
\]
Averaging over $n$ concludes.
\end{proof}

\subsection{Balance limits speed on invariant sets}\label{sec:speed_limit}

Along the gradient flow, the balance is conserved, so $\nabla L(\theta)$ is tangent to $\Hset(c)$.
Gradient flow on $\Hset(c)$ is therefore the gradient flow of the restricted loss $L|_{\Hset(c)}$ associated with the metric that $\Hset(c)$ inherits from $\Theta$.
By \Cref{thm:unique_rescaling}, a rescaling identifies the circulating parts of any two invariant sets, and $L$ is invariant under rescalings.
On circulating parameters, the invariant sets therefore share the same loss landscape and differ only in their metric.

For a hidden neuron $v$ with $c_v\neq0$, we call \emph{larger side} of $v$ the vector
\[
\hat\theta_v:=\begin{cases}\theta_v^+ & \text{if } c_v>0,\\ \theta_v^- & \text{if } c_v<0,\end{cases}
\qquad\text{so that}\qquad
\lVert{\hat\theta_v}\rVert^2=|c_v|+\norm{\check{\theta}_v}^2\ \ge\ |c_v|
\]
on $\Hset(c)$, where $\check{\theta}_v$ denotes the other side (the \emph{smaller side}).
The dead locus $\tilde{\mathcal D}(c_v)$ is the set where the smaller side vanishes and $\lVert \hat\theta_v \rVert$ attains its minimum $\sqrt{|c_v|}$ (\Cref{lem:dead_locus_neuron}).

The quadric $\mathcal Q(c_v)$ of \Cref{fig:dead_locus} has a simple shape.
Fixing the smaller side $\check{\theta}_v$, the larger side ranges over a sphere of radius $\sqrt{|c_v|+\norm{\check{\theta}_v}^2}$, so $\mathcal Q(c_v)$ is a family of spheres indexed by the smaller side.
The smallest of these spheres, of radius $\sqrt{|c_v|}$, is the dead locus $\tilde{\mathcal D}(c_v)$.
On $\Hset(0)$, the spheres have radius $\norm{\check{\theta}_v}$ and shrink to a point at the cone apex.
The following lemma states the consequence for the direction of the larger side.

\begin{lemma}[Reorientation of the larger side]\label{lem:turning}
Let $v\in\tV$ with $c_v\neq0$, and let $\gamma$ be an absolutely continuous curve in $\mathcal Q(c_v)$ along which the direction $\hat\theta_v/\lVert{\hat\theta_v\rVert}$ sweeps an angle $\Phi$, measured as the length of its path on the unit sphere.
Then the Euclidean length of $\gamma$ is at least $\sqrt{|c_v|}\,\Phi$.
Equality holds for an arc of a great circle of the dead locus $\tilde{\mathcal D}(c_v)$.
\end{lemma}

\begin{proof}
Write $\gamma=(\theta_v^+,\theta_v^-)\in\R^{|\mathcal N^+(v)|}\times\R^{|\mathcal N^-(v)|}$, so that $\norm{\dot\gamma}^2=\lVert{\dot\theta_v^+\rVert}^2+\lVert{\dot\theta_v^-\rVert}^2\ge\lVert{\dot{\hat\theta}_v\rVert}^2$, since $\hat\theta_v$ is one of the two components.
On $\mathcal Q(c_v)$ we have $\lVert{\hat\theta_v\rVert}\ge\sqrt{|c_v|}>0$, so we can write $\hat\theta_v=\lVert{\hat\theta_v\rVert}\,\hat u_v$ with $\hat u_v$ a piecewise $C^1$ unit vector.
Differentiating, $\dot{\hat\theta}_v=\frac{\dd}{\dd t}\lVert{\hat\theta_v\rVert}\,\hat u_v+\lVert{\hat\theta_v \rVert}\,\dot{\hat u}_v$, and the two terms are orthogonal because $\hat u_v\cdot\dot{\hat u}_v=0$.
Hence $\lVert{\dot\gamma\rVert}\ge\lVert{\dot{\hat\theta}_v\rVert}\ge\lVert{\hat\theta_v \rVert}\,\lVert{\dot{\hat u}_v \rVert}\ge\sqrt{|c_v|}\,\lVert{\dot{\hat u}_v\rVert}$.
Integrating gives the bound.
Along a great circle of $\tilde{\mathcal D}(c_v)$, the smaller side is zero and $\lVert{\hat\theta_v \rVert}=\sqrt{|c_v|}$, so all three inequalities are equalities.
\end{proof}

Turning the larger side of $v$ therefore costs at least $\sqrt{|c_v|}$ per radian, and its direction becomes stiffer as $|c_v|$ grows.
On $\Hset(0)$, there is no such cost, as near the apex a short path can change both directions.
The next theorem turns this observation into a bound on gradient flow for the whole network.

\begin{theorem}[Speed limit]\label{thm:speed_limit}
Let $\theta(t)$ be a gradient flow trajectory on $\Hset(c)$ and let $t^*>0$.
For every $v\in\tV$ with $c_v\neq0$, let $\Phi_v$ be the angle swept by the direction $\hat\theta_v/\lVert{\hat\theta_v\rVert}$ during $[0,t^*]$, that is, the length of its path on the unit sphere.
In particular, $\Phi_v$ is at least the angle between the initial and final directions. Then
\begin{equation}\label{eq:speed_limit}
t^*\,\bigl(L(\theta(0))-L(\theta(t^*))\bigr)\ \ge\ \kappa\sum_{v:c_v\neq 0}|c_v|\,\Phi_v^2,
\end{equation}
where $\kappa=1$ if no edge $(v,w)$ goes from a neuron with $c_v<0$ to a neuron with $c_w>0$, and $\kappa=\frac12$ otherwise.
\end{theorem}

\begin{proof}

By the proof of \Cref{lem:turning}, $\lVert{\dot{\hat\theta}_v\rVert}\ge\sqrt{|c_v|}\,\lVert{\dot{\hat u}_v
\rVert}$. 
Integrating over $[0,t^*]$ gives 
\begin{equation}\label{eq:prooftime1}
\int_0^{t^*}\lVert{\dot{\hat\theta}_v\rVert}\,\dd t\ge\sqrt{|c_v|}\,\Phi_v.
\end{equation}

An edge $(a,b)$ belongs to the out-weights $\theta_a^-$ and to the in-weights $\theta_b^+$.
It therefore lies in at most two larger sides, and in both $\hat\theta_a$ and $\hat\theta_b$ only if $c_a<0<c_b$.
Hence, at every time, 
\begin{equation}\label{eq:prooftime2}
\kappa\sum_v\lVert{\dot{\hat\theta}_v\rVert}^2\le\lVert{\dot\theta\rVert}^2.
\end{equation}

By \Cref{eq:prooftime1} and the Cauchy--Schwarz inequality in time,
\[
|c_v|\,\Phi_v^2\le\Bigl(\int_0^{t^*}\lVert{\dot{\hat\theta}_v}\rVert\,\dd t\Bigr)^2\le t^*\int_0^{t^*}\lVert{\dot{\hat\theta}_v\rVert}^2\,\dd t .
\]
Multiplying by $\kappa$ and summing over $v$, \Cref{eq:prooftime2} gives $\kappa\sum_{v:c_v\neq 0}|c_v|\Phi_v^2\le t^*\int_0^{t^*}\lVert{\dot\theta\rVert}^2\dd t$.
Along gradient flow, $\frac{\dd}{\dd t}L(\theta(t))=-\lVert{\dot\theta(t)\rVert}^2$, so the right-hand side equals $t^*\,(L(\theta(0))-L(\theta(t^*)))$.
\end{proof}

\begin{figure}[t]
  \centering
  \includegraphics[width=\linewidth]{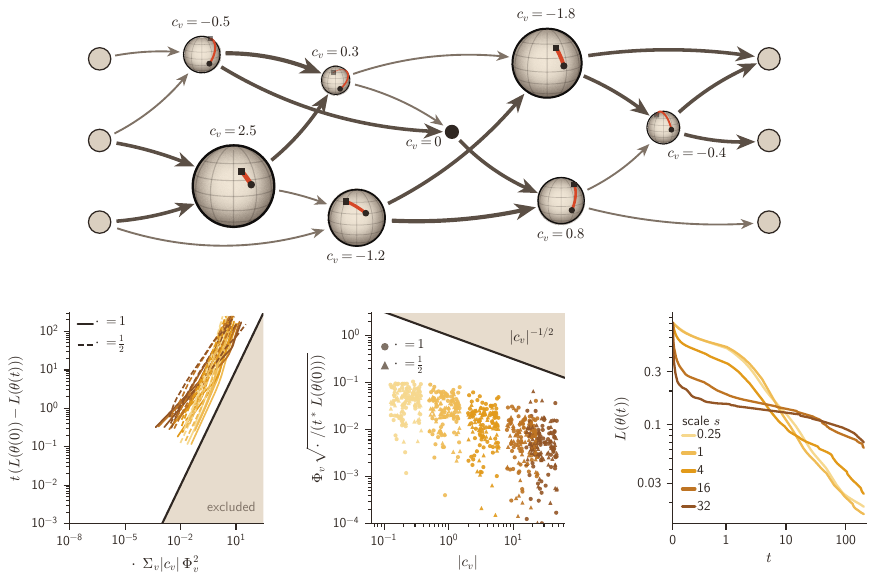}
  \caption{Top: cartoon visualization of the speed limit (\Cref{thm:speed_limit}). For every hidden neuron, the edges on its larger side are colored in a darker tone. The larger $|c_v|$ is, the larger the minimum norm of the larger side, and the less distance the parameter vector can cover in a given time. Bottom: speed limit on $\Hset(s\,\bar c)$ for a teacher--student $8$--$12$--$12$--$4$ ReLU network.
  The same initialization is moved onto $\Hset(s\,\bar c)$ by the unique rescaling, for the scales $s$ in the legend, so all runs start from the same function and loss.
  Solid lines and circles: all balances have the same sign ($\kappa=1$). Dashed lines and triangles: mixed signs ($\kappa=\frac12$). Three seeds each.
  Left: left- versus right-hand side of \eqref{eq:speed_limit} along each trajectory. The grey region is excluded by \Cref{thm:speed_limit}.
  Middle: angle swept by the larger side of each neuron at $t^*=200$, rescaled so that the bound of Corollary~\ref{cor:frozen} becomes $|c_v|^{-1/2}$ (solid line).
  Right: training loss of one seed with balances of the same sign.}
  \label{fig:speed_limit}
\end{figure}

\Cref{thm:speed_limit} holds for any DAG, any batch, and any differentiable loss.
It tells us that we can think of the directions of inputs or outputs (depending on the sign of $c_v$) of every hidden neuron as vectors on a sphere whose radius is at least $\sqrt{|c_v|}$, meaning that training has a harder time turning it by a fixed angle when $|c_v|$ is large (see the top of \Cref{fig:speed_limit}).
For a single neuron with a scalar output, the stiffening of the larger side is the asymmetry between upstream and downstream initializations described by \citet{kunin2024}.
\Cref{thm:speed_limit} makes it non-asymptotic and extends it to whole networks.

\begin{corollary}[Frozen directions]\label{cor:frozen}
Assume $L\ge0$. Then, for every $v$ with $c_v\neq0$,
\[
\Phi_v\le\sqrt{\frac{t^*\,L(\theta(0))}{\kappa\,|c_v|}} .
\]
In particular, the larger side of $v$ keeps its direction on time scales much shorter than $|c_v|/L(\theta(0))$.
\end{corollary}
If $c_v<0$ and $v$ has a single out-neighbor, the larger side is a single weight. 
Its direction $u$ lives on $S^0=\{\pm1\}$ and never changes, which is the topological obstruction in \citet{nurisso2024a}.

\paragraph{Experiment.}
We test \Cref{thm:speed_limit} in a teacher--student setting.
The student and the teacher are $8$--$12$--$12$--$4$ ReLU networks, with squared loss on $N=200$ Gaussian inputs.
We fix a random initialization and a balance vector $\bar c$ with $|\bar c_v|\in[0.5,1.5]$.
The signs of $\bar c$ are either all equal or random.
For each scale $s\in\{0.25,1,4,16,32\}$, we move the initialization onto $\Hset(s\,\bar c)$ with the unique rescaling of \Cref{thm:unique_rescaling} (\Cref{alg:rescaling}).
All runs therefore start from the same function and the same loss.
We approximate gradient flow up to $t^*=200$ by gradient descent with steps small enough that the balance drifts by less than $0.3\%$ in all but two runs, and by less than $2\%$ in all runs.

\Cref{fig:speed_limit} confirms the bound: no trajectory enters the excluded region (left panel).
In \Cref{fig:speed_limit} (middle panel), across all neurons, scales, and seeds, the angle swept by the larger side satisfies the bound of Corollary~\ref{cor:frozen}.
The loss curves in \Cref{fig:speed_limit} (right) show the mechanism behind this.
For large $s$, the loss first drops faster because the amplitude and the smaller sides move freely.
Afterward, progress slows down because the directions of the larger sides rotate slowly.

\subsection{Dead locus dynamics}\label{sec:traversal_dead-locus}

In \Cref{sec:spherical_fibres} we saw that zero subroutines, implemented by neurons whose parameter $\theta_v$ belongs to $\tilde{\mathcal D}(c_v)$, i.e., respecting the condition $\|\theta_v^+\|\|\theta_v^-\|=0$, could be the cause of additional parameter redundancy.
Here we describe the dynamics locally around those parameters.

\begin{proposition}\label{prop:gradient_dead_locus}
    Let $v\in\tV$ and $\theta_v\in\tilde{\mathcal D}(c_v)$.
    \begin{itemize}
      \item If $c_v\geq0$, then $g_v^+=0$.
      \item If $c_v\leq0$, then $g_v^-=0$.
    \end{itemize}
    \end{proposition}
\begin{proof}
    If $c_v\geq0$, then $\theta_v^-=0$, and \Cref{lem:neuron_gradient} gives $g_v^+=\frac1N\sum_n\sigma'(z_{v,n})\langle0,\chi_{v,n}\rangle x_{v,n}=0$.
    If $c_v\leq0$, then $\theta_v^+=0$, so $z_{v,n}=0$ and $\sigma(z_{v,n})=0$ for every $n$, and $g_v^-=0$.
\end{proof}

For $c_v\neq 0$, \Cref{prop:gradient_dead_locus} reads as an orthogonality condition forcing $\dot \theta_v$ to be orthogonal to $\tilde{\mathcal{D}}(c_v)$ for any trajectory meeting it.
This means that, if they meet the dead locus of a neuron (i.e., an embedded subnetwork), trajectories can only do so orthogonally.
This is consistent with the fact that for fixed parameters outside of $\theta_v$, the set $\{\theta: \theta_v\in \tilde{\mathcal D}(c_v)\}$ is contained in the level set of the loss.
As a consequence, in $\mathcal Q(c_v)$ the (geometric) curve associated with the trajectory can intersect $\tilde{\mathcal D}(c_v)$ only at isolated points: the dynamics unfolds almost exclusively in the circulating part.
For $c_v=0$, the dynamics is trapped as $\norm{g_v}=0$ and $\Hset(0)$ is thus topologically connected but dynamically disconnected.

\begin{remark}[Convention-dependence]
  Under the convention $\sigma'(0)=0$ (as in PyTorch), \Cref{lem:neuron_gradient} gives $g_v^+=\sigma'(0)\frac1N\sum_n\langle\theta_v^-,\chi_{v,n}\rangle x_{v,n}=0$ and the dynamics is also trapped in $\mathcal{\tilde D}(c_v)$ for $c_v<0$.
  With $\sigma'(0)\neq0$, it generically leaves the dead locus.
\end{remark}

\begin{proposition}[Revival rate]\label{prop:revival_rate}
    Let $c_v>0$ and $\theta_v=(\theta_v^+,0)\in\tilde{\mathcal D}(c_v)$, and define
    \[
      m_v:=\frac1N\sum_{n=1}^N\sigma\bigl(\langle u_v^+,x_{v,n}\rangle\bigr)\,\chi_{v,n}.
    \]
    Then $g_v^-=\sqrt{c_v}\,m_v$.
    If the gradient flow trajectory $\theta(t)$ starting at $\theta$ is $C^1$ near $t=0$ and $\dot\theta(0^+)=-g(\theta(0))$, then the right derivative of $P_v(\theta(t))$ at $t=0$ is $\dot P_v(0^+)=c_v\norm{m_v}$.
\end{proposition}
\begin{proof}
    Since $\norm{\theta_v^+}=\sqrt{c_v}$, positive homogeneity gives $\sigma(z_{v,n})=\sqrt{c_v}\,\sigma(\langle u_v^+,x_{v,n}\rangle)$, and \Cref{lem:neuron_gradient} gives $g_v^-=\sqrt{c_v}\,m_v$.
    Since $P_v(\theta(0))=0$, $\theta_v^-(0)=0$ and $\dot\theta_v^-(0)=-g_v^-$, we get $\dot P_v(0^+)=\lim_{t\to0^+}\norm{\theta_v^+(t)}\,\norm{\theta_v^-(t)}/t=\sqrt{c_v}\,\norm{g_v^-}=c_v\norm{m_v}$.
\end{proof}

The revival rate of a neuron from its dead configuration is thus proportional to $c_v$, because $m_v$ does not depend on $c_v$.
Indeed, $m_v$ depends on $\theta_v$ only through the direction $u_v^+$.
The inputs $x_{v,n}$ depend only on parameters upstream of $v$.
Since $\theta_v^-=0$, neuron $v$ sends no signal forward, so the backward signals $\chi_{v,n}$ do not depend on $\theta_v$ either.
Placing the same dead neuron at different balances, i.e., changing $\norm{\theta_v^+}=\sqrt{c_v}$ with $u_v^+$ and all parameters outside $v$ fixed, therefore leaves $m_v$ unchanged and scales the revival rate linearly with $c_v$.
In particular, the rate vanishes as $c_v\to0$, consistent with $\Hset (0)$ being absorbing.

\begin{figure}[t]
  \centering
  \includegraphics[width=\linewidth]{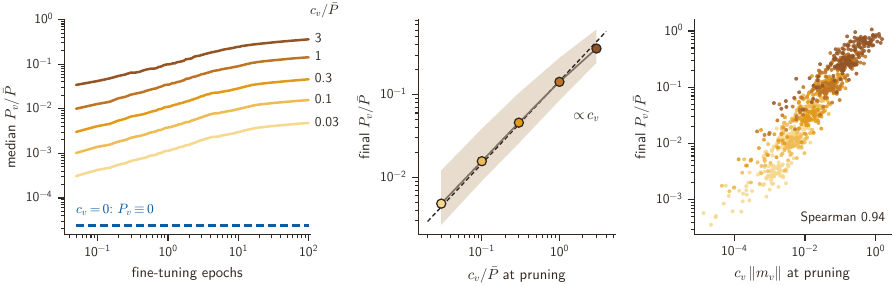}
  \caption{(MNIST, $784$--$256$--$256$--$10$). Left: median amplitude $P_v$ of the pruned neurons during fine-tuning, normalized by the median amplitude $\bar P$ of the trained network. The dashed line represents neurons pruned at $\theta_v=0$ ($c_v=0$), which receive no gradient. Middle: final amplitude against $c_v$ (dots: medians, band: interquartile range, dashed: slope one). Right: final amplitude of each pruned neuron against $c_v\norm{m_v}$ at pruning.}
  \label{fig:pruning}
\end{figure}

\paragraph{Numerical experiments: pruning and revival.}
We train a ReLU MLP on MNIST, rescale it to $\Hset(0)$ with \Cref{alg:rescaling}, and prune a random $30\%$ of its hidden neurons by placing each on $\tilde{\mathcal D}(c_v)$, i.e., $\norm{\theta_v^+}^2=c_v$ and $\theta_v^-=0$, for different $c_v\geq0$.
All variants implement the same pruned function, and we resume training with SGD for $100$ epochs without the pruning mask.
Neurons pruned at $c_v=0$ stay dead, while all neurons pruned at $c_v>0$ leave the dead locus (\Cref{fig:pruning}, left).
Their final amplitude is proportional to $c_v$ (\Cref{fig:pruning}, middle and right), consistent with the instantaneous picture in \Cref{prop:revival_rate}.

Understanding the dead locus dynamics can be relevant when studying neurons with a single output, since $\tilde{\mathcal D}(c_v)$ has codimension $1$ in $\mathcal Q(c_v)$ for $c_v>0$.
Reaching $\tilde{\mathcal D}(c_v)$ in higher dimensions would require non-generic dynamics.

\subsection{Synthesis: on the choice of \texorpdfstring{$c$}{c}}\label{sec:synthesis_choice-of-c}

The dynamical effect of a rescaling can be emulated, and in particular inverted, by tuning the learning rate on each edge separately.
In fact, allowing for heterogeneous per-edge learning rates achieves a strictly larger family of dynamics than rescalings do.
We argue that the value of understanding invariant sets is therefore not to find a rescaling that optimizes training dynamics, but to recognize an implicit bias fixed at initialization, namely a per-neuron trade-off between the learning speeds of the in- and out-weight blocks.

\subsubsection{Per-edge learning rates}

Let $\eta\in\R_{>0}^{|E|}$ be per-edge learning rates so that gradient flow reads $\dot\theta=-\eta\odot g(\theta)$.
An \emph{$\eta$-gradient flow} from $\theta_0$ on $[0,\tau)$ is an absolutely continuous curve $\psi$ with $\psi(0)=\theta_0$ and
\begin{equation}\label{eq:eta_flow}
  \dot\psi(t)=-\eta\odot\nabla L(\psi(t))\qquad\text{for a.e.\ }t\in[0,\tau).
\end{equation}
For $\eta=\mathbbm{1}$ we call it a \emph{uniform-rate} gradient flow.

\begin{remark}\label{remark:eta_c_law}
  Conservation laws are generalized when considering non-uniform learning rates.
  For a vector $x$ indexed by a set of edges $E'\subseteq E$, write $\norm{x}_\eta^2:=\sum_{e\in E'}x_e^2/\eta_e$.
  Then, for every hidden neuron $v\in\tV$,
  \[
    c^\eta_v:=\norm{\theta_v^+}_\eta^2-\norm{\theta_v^-}_\eta^2
    =\sum_{i:i\to v}\frac{\theta_{(i,v)}^2}{\eta_{(i,v)}}-\sum_{j:v\to j}\frac{\theta_{(v,j)}^2}{\eta_{(v,j)}}
    \]
    is constant along $\eta$-flows, by the computation of \Cref{eq:conservation} with $\dot\theta_e/\eta_e=-g_e$.
    In other words, $c^\eta=\tilde B(\eta^{-1}\odot\theta^2)$ is conserved and the invariant sets become $\Hset^\eta(c)=\{\theta\in\Theta:\tilde B(\eta^{-1}\odot\theta^2)=c\}$.
    For $\eta=\mathbbm{1}$ we recover $c=\tilde B\theta^2$ and $\Hset(c)$.
\end{remark}

\subsubsection{Rescalings are less expressive than per-edge learning rates}
We start with the usual $\alpha\in\groupG$, write $T_\alpha=\operatorname{diag}(s_\alpha)$ with $s_\alpha=\operatorname{exp}(\tilde B^\top\log\alpha)\in\R^{|E|}_{>0}$, i.e., $(s_\alpha)_{(u,v)}=\alpha_v/\alpha_u$, with the convention $\alpha_u=1$ for $u\in V_I\cup V_O$.

\begin{proposition}[Rescalings are learning-rate choices]\label{prop:rescaling_learning_rates}
Let $\alpha\in\groupG$ with $L\circ T_\alpha=L$, and set $\eta=s_\alpha^{-2}$.
Then for every $\theta_0\in\Theta$ and $\tau\in(0,\infty]$, the map $\varphi\mapsto T_\alpha^{-1}\varphi$ is a bijection from the uniform-rate gradient flows from $T_\alpha\theta_0$ on $[0,\tau)$ onto the $\eta$-gradient flows from $\theta_0$ on $[0,\tau)$.
\end{proposition}

\begin{proof}
Let $\psi:=T_\alpha^{-1}\varphi$, so that $\varphi=T_\alpha\psi$.
Since $T_\alpha$ is a linear isomorphism, $\psi$ is absolutely continuous if and only if $\varphi$ is, and $\psi(0)=\theta_0$ if and only if $\varphi(0)=T_\alpha\theta_0$, which matches the initial conditions of the statement.
Then, for a.e.\ $t\in[0,\tau)$,
\begin{align*}
  \dot\varphi=-\nabla L(\varphi)
  &\iff T_\alpha^{-1}\dot\varphi=-T_\alpha^{-1}\nabla L(\varphi)\\
  &\overset{\text{def}}{\iff}\dot\psi=-T_\alpha^{-1}\nabla L(T_\alpha\psi)\\
  &\overset{*}{\iff}\dot\psi=-T_\alpha^{-1}T_\alpha^{-\top}\nabla L(\psi)
  =-T_\alpha^{-2}\nabla L(\psi)
  =-\operatorname{diag}(s_\alpha^{-2})\,\nabla L(\psi),
\end{align*}
where $T_\alpha^{-1}T_\alpha^{-\top}=T_\alpha^{-2}$ because $T_\alpha$ is diagonal.
In step $\overset{*}{\iff}$ we used the equivariance of the gradient, $\nabla L(T_\alpha\theta)=T_\alpha^{-\top}\nabla L(\theta)$.
Where $L$ is differentiable, it follows from differentiating $L\circ T_\alpha=L$.
At the remaining points, $\nabla L$ is the back-propagated gradient with the convention for $\sigma'(0)$, and the identity follows from \Cref{lem:neuron_gradient}: $T_\alpha$ multiplies the pre-activation and the activation of every neuron $v$ by $\alpha_v>0$ and the backward signal $\partial\ell/\partial z_v$ by $\alpha_v^{-1}$, while $\sigma'(\alpha_v z)=\sigma'(z)$, so $\partial L/\partial\theta_{(u,v)}$ is multiplied by $\alpha_u/\alpha_v=(s_\alpha)^{-1}_{(u,v)}$.
The last equality is \Cref{eq:eta_flow} with $\eta=s_\alpha^{-2}$.
\end{proof}

\Cref{prop:rescaling_learning_rates} tells us that a uniform-rate gradient flow trajectory $\varphi:[0, \tau)\to \Hset(\tilde B(T_\alpha\theta_0)^2)$ obtained from any rescaled initialization $T_\alpha\theta_0$ and mapped back to $\Hset(\tilde B \theta_0^2)$ with $\varphi \mapsto T_\alpha^{-1}\varphi$, is also a gradient flow trajectory from $\theta_0$ for modified per-edge learning rates.

The converse fails: not every choice of learning rates yields dynamics achievable by a rescaling.
Indeed, the learning rates obtainable from rescalings form the set $\{s_\alpha^{-2}:\alpha\in\groupG\}=\mathrm{diag}(\operatorname{exp}(\operatorname{Im}\tilde B^\top))$, whose dimension is $\operatorname{rank}\tilde B^\top=|\tV|<|E|$.

\begin{example}[Non-equivalence]\label{ex:lr_not_rescaling}
Consider one hidden neuron with two inputs and one output, $\theta=(\theta_1,\theta_2,\theta_3)$ and $f_\theta(x)=\theta_3\,\sigma(z)$ with $z=\theta_1x_1+\theta_2x_2$.
Take a single datum $x=(1,1)$ with target $y=0$, the MSE loss $L(\theta)=\tfrac12 f_\theta(x)^2$ and initialization $\theta_0=(1,1,1)$.
By symmetry of the role of $\theta_1$ and $\theta_2$, any uniform-rate gradient flow $\varphi$ initialized at $T_\alpha\theta_0$ stays in the plane $\Pi=\{\theta:\theta_1=\theta_2\}$ at any time.
However, with learning rates $\eta=(1,2,1)$, the $\eta$-flow $\psi$ from $\theta_0$ leaves $\Pi$ immediately.
Indeed, near $\theta_0$ we have $z>0$, so $L$ is polynomial there and $\psi$ is $C^1$ at $t=0$.
Since $\frac{\partial L}{\partial \theta_1}(\theta_0)=\frac{\partial L}{\partial \theta_2}(\theta_0)=1$, we have
\[
  \frac{\dd}{\dd t}(\psi_1-\psi_2)(0)=-(\eta_1-\eta_2)=2\neq0.
\]
Rescaling applies the same value $\alpha_v$ to all input edges of $v$; therefore, symmetry is preserved inside that block, whereas it can be broken with per-edge learning rates.
\end{example}

\section{Discussion}

This paper concludes a series of works on the invariant sets that the rescaling symmetry of ReLU networks induces in parameter space.
Where \citet{nurisso2024a,nurisso2025} studied one invariant set at a time, we compared the sets indexed by different balance vectors.
On circulating parameters, the comparison is trivial in a precise sense.
Every orbit meets every invariant set exactly once (\Cref{thm:unique_rescaling}), so all circulating invariant sets are homeomorphic and realize the same functions, and the balance is merely a choice of coordinates.
The invariant sets differ only along the non-circulating locus, where a dead neuron is represented by a sphere of radius $\sqrt{|c_v|}$, possibly restricted by the conservation laws at other hidden neurons, on $\Hset(c)$ and by a single singular point on $\Hset(0)$.
By the real Kempf--Ness theorem, this collapse is exactly what makes $\Hset(0)$ the GIT quotient of the parameter space, and therefore the natural place to compute rescaling-invariant quantities such as the invariant flatness measures proposed in response to \citet{dinh2017}.
 
On $\Hset(c)$ with $c>0$, gradient flow can, in general, escape from the dead locus, and a dead neuron revives at a rate proportional to its balance (\Cref{prop:revival_rate}).
On $\Hset(0)$ the dead locus is absorbing (\Cref{prop:gradient_dead_locus}).
The balance thus trades identifiability for plasticity, neuron by neuron.
The trade-off is relevant to methods that optimize on, or repeatedly project onto, the balanced set \citep{stock2019equi,saul2023,alexos2025pacai}, and to weight decay, which drives training toward it \citep{lindsey2025,kunin2020}.
In all these cases, a neuron that dies, or is pruned on both sides, stays dead.
Finally, interpreting conserved quantities as implicit biases on the learning rates helps us understand and control the training dynamics.
The dynamical impact of the specific choice of balance, and thus of learning rate, involves a trade-off between the learning regime \citep{kunin2024} and the topological properties of the loss landscape \citep{nurisso2024a,nurisso2025}.

Our analysis is limited to the rescaling symmetry and to the dead neurons it induces, those with vanishing input or output weights.
Permutations, i.e., automorphisms of $G$, remain, so $\Hset(0)$ should be seen as a quotient by the rescaling action rather than a fully identifiable parametrization of the functions realizable by the neural network.
For a finite group $\Gamma$ of such automorphisms, the natural candidate for the full quotient is $\Hset(0)/\Gamma$, and whether the Kempf--Ness description extends to the group generated by $\groupG$ and $\Gamma$, whose maximal compact subgroup is $\Gamma$ rather than the trivial group, is not addressed here.
Moreover, ReLU neurons that are inactive on all data have a null gradient and do not revive under any balance; the functional quotient is then coarser than $\Theta/\!\!/\groupG$, and how much of \Cref{subsec:top_structure,subsec:git_quotient} survives this further identification is open.
The dynamical results are stated for gradient flow, while discrete steps, momentum, adaptive methods, and weight decay all break the conservation law \citep{kunin2020}.
Natural next steps include an exact account of how the balance shapes learning away from the dead locus, complementing \citet{kunin2024}, and studying layer normalization, which introduces a further scale invariance with its own conserved quantities. 

\newpage

\acks{
MN thanks Giovanni Luca Marchetti for the insightful discussions.
This study was carried out within the FAIR - Future Artificial Intelligence Research and received funding from the European Union Next-GenerationEU (PIANO NAZIONALE DI RIPRESA E RESILIENZA (PNRR) – MISSIONE 4 COMPONENTE 2, INVESTIMENTO 1.3 – D.D. 1555 11/10/2022, PE00000013).}


\vskip 0.2in
\bibliography{quotient}

\end{document}